\documentclass[10pt,twocolumn,letterpaper]{article}
\AddToHookNext{shipout/foreground}{%
  \put(\dimexpr1in+\oddsidemargin\relax,\dimexpr-1in-\topmargin-\headheight-\headsep-\textheight-2pt\relax){%
    \shortstack[l]{\rule{0.18\textwidth}{0.4pt}\\[2pt]
      \footnotesize $^{\ast}$\,Work done during an internship at Adobe Research.}}%
}

\usepackage[pagenumbers]{cvpr} % To force page numbers, e.g. for an arXiv version

\usepackage{booktabs}
\usepackage{multirow}
\usepackage{graphicx}
\usepackage{listings}
\usepackage{tcolorbox}
\usepackage{marvosym}
\tcbuselibrary{listings,breakable}

\definecolor{cvprblue}{rgb}{0.21,0.49,0.74}

\usepackage{xcolor}
\definecolor{deltablue}{RGB}{75,120,155}
\usepackage[pagebackref,breaklinks,colorlinks,allcolors=cvprblue]{hyperref}

\def\confName{CVPR}
\def\confYear{2027}

\title{PreciseGen: Enabling Precise Image Generation and Editing in Unified Multimodal Models}

\author{
    Yawen Luo$^{1,\ast}$ \ 
    Nanxuan Zhao$^{2,\dagger}$ \ 
    Ziwen Chen$^{2}$ \ 
    Difan Liu$^{2}$ \\
    Haitian Zheng$^{2}$ \ 
    Krishna Kumar Singh$^{2}$ \ 
    Yiran Xu$^{2,\dagger}$ \ 
    Tianfan Xue$^{1,3,}$\textsuperscript{\Letter} \\[4pt]
    $^1$MMLab, CUHK \quad
    $^2$Adobe Research \quad
    $^3$CPII under InnoHK \\[1pt]
    $^{\dagger}$Co-advisors \quad
    \textsuperscript{\Letter}Corresponding author \\
    \textit{\{luoyw0207@gmail.com,\enspace tfxue@ie.cuhk.edu.hk\}} \\[4pt]
    \textcolor{magenta}{\url{https://luo0207.github.io/PreciseGen/}}
}

\begin{document}

\twocolumn[{%
\renewcommand\twocolumn[1][]{#1}%
\vspace*{-0.5cm}
\maketitle

\begin{center}
    \centering
    \captionsetup{type=figure}
    \vspace{-20pt}
    \includegraphics[width=0.8\linewidth]{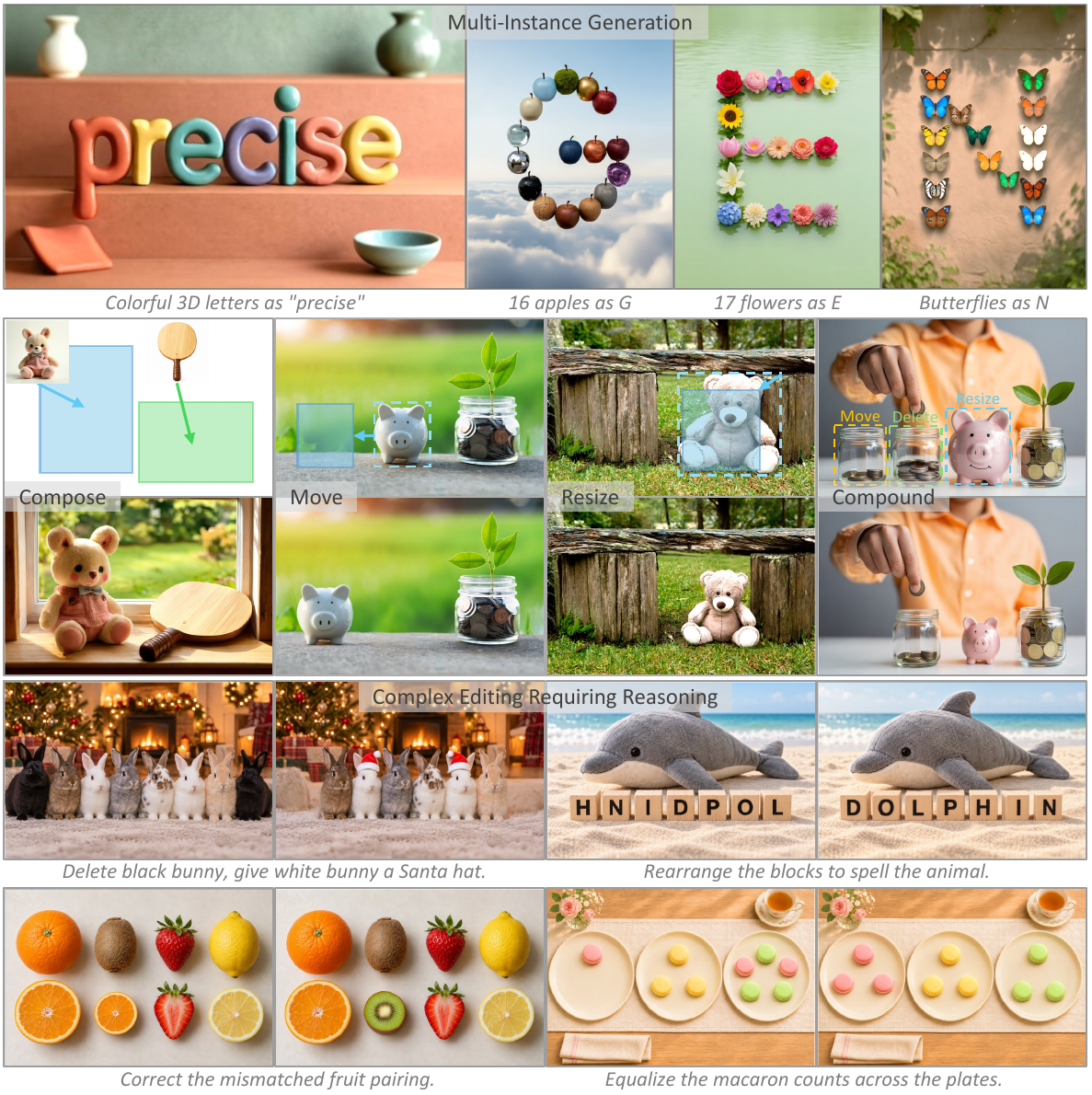}
    \vspace{-5pt}
    \captionof{figure}{Overview of PreciseGen's capabilities.
    PreciseGen unlocks fine-grained visual synthesis in unified
    multimodal models. Here we showcase representative tasks
    including multi-instance generation, atomic and compound
    spatial manipulation, and complex reasoning-driven editing.
    Additional results are provided in the supplementary material.}
    \label{fig:teaser}
\end{center}%
}]

\begin{abstract}
Existing unified multimodal models (UMMs) struggle with fine-grained image generation and editing, such as multi-object composition and precise spatial manipulation. This limitation mainly stems from an internal capability disconnect: although the understanding tower exhibits strong visual grounding and planning, UMMs lack an effective mechanism to transfer these priors to the generation tower for precise synthesis. To bridge this gap, we propose PreciseGen, a Plan-and-Execute framework where the understanding tower constructs an explicit object-level plan of bounding box coordinates and captions to guide visual token generation. Since the generation tower struggles to directly interpret and follow textual coordinates, we introduce two coarse-to-fine designs to faithfully execute this plan. First, Region-Aware Routing Attention routes each object caption solely to visual tokens within its planned box during joint attention, enabling token-level localization. Second, since visual tokens are downsampled patches, boundary tokens mix inside and outside pixels, leaving exact box edges ambiguous under token-level routing. Boundary-Aligned RoPE therefore shifts the RoPE position indices of these boundary tokens to the box edges when attending to their corresponding object caption, injecting precise boundary information for sub-token alignment. Notably, both designs require no additional trainable parameters or modules. Furthermore, we construct PreciseGen360K, a high-quality dataset providing bounding boxes and descriptions for individual objects in generation and target objects in editing. Extensive experiments demonstrate that PreciseGen significantly boosts fine-grained visual synthesis in UMMs, paving the way for highly controllable and interactive generation systems. Code and dataset are available on our \href{https://luo0207.github.io/PreciseGen/}{project page}.

\end{abstract}

\section{Introduction}
\label{sec:intro}
Unified Multimodal Models (UMMs) merge understanding and generation towers within a single architecture~\cite{deng2025bagel,sensenova2026sensenovau1,wang2026deepgen,song2026joyai} and jointly train them on both tasks, expecting the two capabilities to benefit each other. 
With stronger semantic comprehension, UMMs have advanced image generation and editing beyond traditional text-to-image models~\cite{rombach2021sd,labs2025flux} by better handling complex instructions. 
However, current UMMs remain limited in fine-grained generation and editing. Specifically, they lack accurate control over multi-object positions and attributes in synthesis, and struggle with precise edits such as relocation and resizing, which hinders their interactivity and practical utility.

\begin{figure}[!t]
  \centering
   \includegraphics[width=1.0\linewidth]{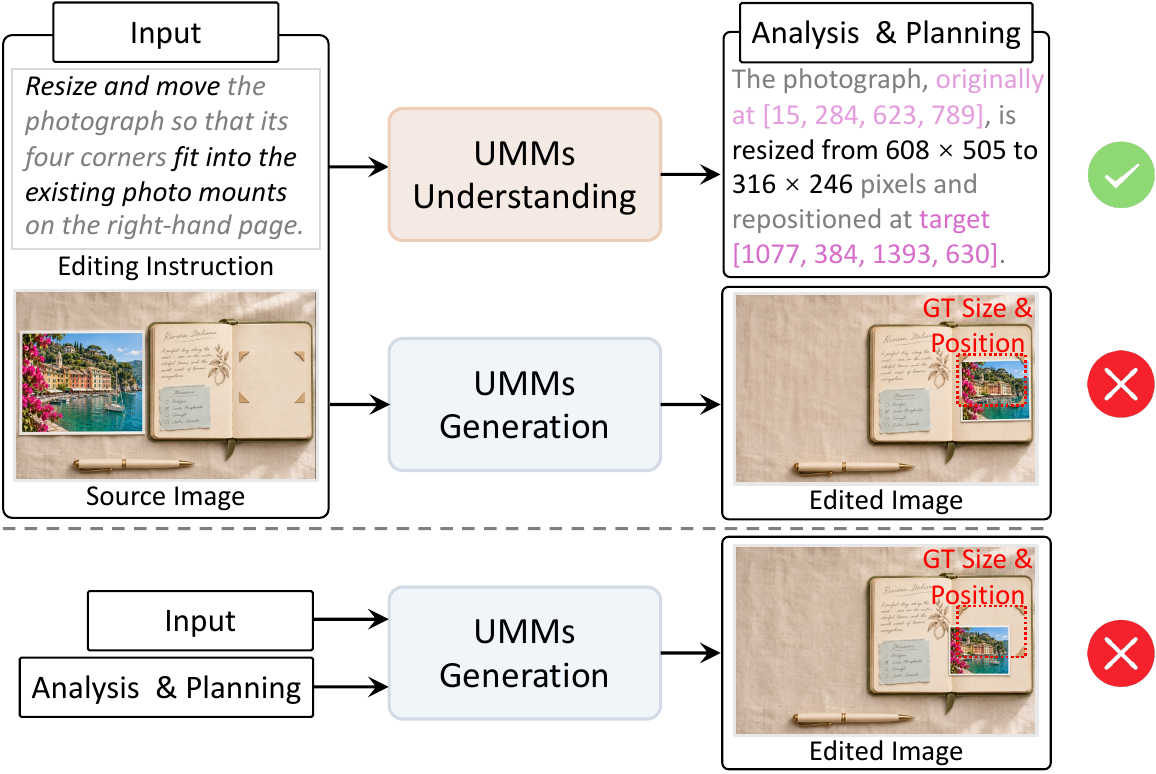}
   \vspace{-20pt}
    \caption{The Capability Disconnect between Understanding and Generation. While the understanding tower can  accurately plan the target size and position (top), the generation tower fails to follow these constraints during direct synthesis (middle) and even when explicitly fed this plan (bottom), highlighting the gap between comprehension and generation in existing UMMs.}
   \label{fig:gap_case}
   \vspace{-12pt}
\end{figure}

% This bottleneck mainly stems from a capability disconnect in current UMMs: while the understanding tower excels at visual grounding and reasoning, these priors remain underutilized during synthesis~\cite{feng2023layoutgpt,li2026lavida,jin2025srum}. 
This bottleneck mainly stems from the underutilization of the understanding tower's visual grounding and reasoning priors during synthesis~\cite{feng2023layoutgpt,li2026lavida,jin2025srum}.
As shown in Fig.~\ref{fig:gap_case}, the understanding tower can accurately specify the target size and coordinates of the photograph (top).
However, direct generation from the same instruction produces an oversized photograph in the wrong position (middle), showing that implicit instruction features alone cannot transfer spatial comprehension into precise synthesis.
Furthermore, even explicitly feeding the planning text into the generation tower still fails (bottom), as it struggles to implicitly map textual coordinates (\textit{e.g.}, ``[1077, 384, 1393, 630]'') to actual 2D locations in the image.
Therefore, unlocking precise controllability in UMMs requires effectively utilizing the understanding tower's grounding and planning capabilities to explicitly guide synthesis, and enabling the generation tower to faithfully execute this guidance. 

To this end, we propose PreciseGen, a framework for precisely controlled image generation and editing in UMMs.
Without relying on external models, our method exploits the UMM's intrinsic comprehension through a Plan-and-Execute paradigm.
In the planning stage, the understanding tower outputs bounding boxes and detailed descriptions, covering individual objects for generation and the edited object only for localized editing.
During execution, these detailed plans are integrated with the original instructions to guide the generation tower.

% However, naively using object-level plans as text prompts is ineffective, as the generation tower struggles to translate numerical coordinates into precise object positioning~\cite{zhou2026metapoint}.
% To address this, we propose two coarse-to-fine injection mechanisms.
To overcome the generation tower's difficulty in translating planned numerical coordinates into precise object positioning~\cite{zhou2026metapoint}, we introduce two coarse-to-fine injection mechanisms.
First, \textit{Region-Aware Routing Attention} identifies each object's visual tokens based on the planned coordinates, making each object-level caption visible solely to its corresponding visual tokens while masking it from all others.
This explicit binding enforces token-level localization by anchoring each object's caption within its target region, while mitigating cross-object attribute leakage by blocking irrelevant descriptions. 
Second, since visual tokens are spatially downsampled, tokens along the box edges contain pixels both inside and outside the box, making token-level routing alone insufficient to inject the exact boundary positions.
To inject this precise boundary information, we propose \textit{Boundary-Aligned RoPE}, which shifts the RoPE position indices of boundary visual tokens from discrete grid locations to the exact box edges when attending to their corresponding object-level caption, facilitating sub-token boundary alignment.
Notably, both designs operate without extra control modules or learnable parameters, effectively preserving the base model's original capabilities.

Beyond model design, existing datasets~\cite{ma2026finet2i,shi2026ConsistCompose,cui2026conceptedit} lack detailed object-level annotations and accurate spatial editing pairs. 
To address this, we construct \textit{PreciseGen360K}, a high-quality dataset of 360K samples providing bounding boxes and captions for individual objects in generation and modified objects before and after editing.
Using Fine-T2I~\cite{ma2026finet2i} and ConceptEdit~\cite{cui2026conceptedit} as our main data sources, we leverage Qwen3.8-27B~\cite{qwen38} for quality filtering and annotation.
Furthermore, to supplement spatial editing pairs, we synthesize edited images via GPT-Image-2.5~\cite{openai2026gptimage25sunburst}.
Since these edited images may deviate from the intended layouts, we re-annotate their bounding boxes and instructions to ensure accurate labeling.

Finally, extensive experiments demonstrate that PreciseGen significantly boosts fine-grained generation and editing in UMMs (Fig.~\ref{fig:teaser}). 
For generation, it achieves the highest mIoU of 82.48\% on COCO-MIG~\cite{zhou2024migc} and excels at complex compositions on T2I-CoReBench~\cite{li2026t2icorebench}.
For editing, our approach boosts the base model's IoU on SpatialEdit-Bench~\cite{xiao2026spatialedit} from 0.176 to 0.826 (+0.650) in positional manipulation and significantly improves reasoning-intensive edits on RefEdit-Bench~\cite{refedit}, while faithfully preserving unedited regions.
In challenging qualitative comparisons, PreciseGen elevates the base model to match or even surpass GPT-Image-2.5~\cite{openai2026gptimage25sunburst}.

In summary, our main contributions are as follows:
\begin{itemize}
    \item We present PreciseGen, a framework for fine-grained image generation and editing in UMMs, which builds upon a Plan-and-Execute paradigm to exploit intrinsic comprehension for guided synthesis without external models.
    \item We introduce Region-Aware Routing Attention and Boundary-Aligned RoPE, two coarse-to-fine mechanisms that inject object-level plans to facilitate token-level localization and sub-token boundary alignment, respectively.
    \item We construct PreciseGen360K, a large-scale dataset providing instance-level bounding boxes and captions for both generation and editing.
\end{itemize}

\section{Related Work}
\label{sec:related_work}

\noindent\textbf{Unified Multimodal Models.} Unified Multimodal Models (UMMs) unify understanding and generation in a single architecture, scaling interleaved pretraining to unlock emergent capabilities~\cite{deng2025bagel,sensenova2026sensenovau1,sensenova2026sensenovavision}. Existing methods either pair an LLM with an external diffusion decoder~\cite{sun2024emu2,ge2024seedx,chen2025blip3,pan2025metaqueries} or model modalities end-to-end in a natively unified backbone~\cite{team2024chameleon,wang2024emu3,xie2025show,ma2025janusflow,deng2025bagel,sensenova2026sensenovau1}. In this paradigm, BAGEL~\cite{deng2025bagel} employs a Mixture-of-Transformers (MoT) design with modality-specific experts interacting via shared attention. Recent works bypass pretrained VAEs to eliminate representational bottlenecks~\cite{sensenova2026sensenovau1,wang2026repforcing,liu2026tuna}. Building on these MoT frameworks, we validate our approach on advanced UMMs. 
% \kr{we need to tell little bit again how UMM is not good enough for precise visual control and need our work here}

\noindent\textbf{Precise Visual Control in Image Generation and Editing.}
Precise controllability is critical for visual synthesis~\cite{xu2026contextgen,wang2025cinemaster,luo2025camclonemaster,shi2026ConsistCompose,zhou2026metapoint,li2023gligen}. 
For layout-controlled generation~\cite{li2023gligen,yang2023reco,zhou2024migc,zhou2024migc++,wang2025ms,wang2024instancediffusion,chen2025lamic,zhou20243dis,zhang2025eligen,zhang2025creatilayout,xu2026contextgen,zhou2025dreamrenderer}, GLIGEN~\cite{li2023gligen} introduces gated grounding modules.
% , and ContextGen~\cite{xu2026contextgen} uses composite layout images with reference-based attention
%
EliGen~\cite{zhang2025eligen} binds entity descriptions to token-level masks via regional attention and extends to editing through inpainting fusion.
With the advancement of UMMs~\cite{deng2025bagel,sensenova2026sensenovau1}, ConsistCompose~\cite{shi2026ConsistCompose} enhances their spatial controllability by embedding layout coordinates into text prompts.
Whereas MetaPoint~\cite{zhou2026metapoint} encodes continuous coordinates as special tokens via native positional encodings, our method establishes explicit region--caption binding by directly anchoring each object caption to the visual tokens within its corresponding region. 
Moreover, while EliGen~\cite{zhang2025eligen} also employs regional binding, its token-level masks cannot distinguish box boundaries that yield the same mask. We therefore propose Boundary-Aligned RoPE to inject continuous box-boundary information, facilitating more accurate alignment with box edges.

% %
% In contrast to EliGen and MetaPoint, which rely on external MLLMs for layout planning, our method uses the UMM's own understanding tower for self-contained planning.
% %
% For spatial execution, we extend EliGen's regional binding~\cite{zhang2025eligen} to UMMs by explicitly routing paired source and target descriptions to their corresponding visual tokens, and further modulate the RoPE between boundary visual tokens and their routed captions to resolve sub-token boundary shifts without the separate coordinate tokens of MetaPoint~\cite{zhou2026metapoint}.
\section{PreciseGen}

\begin{figure*}[!t]
  \centering
   \includegraphics[width=1.0\linewidth]{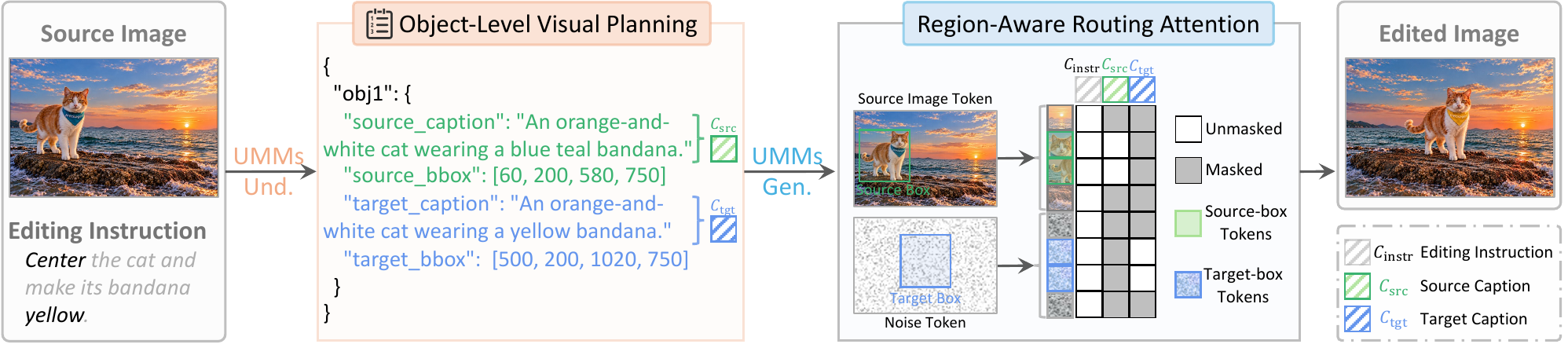}
   \vspace{-20pt}
   \caption{Overall pipeline of PreciseGen. Given a source image and an editing instruction, the understanding tower generates a structured Object-Level Visual Plan specifying fine-grained source/target captions ($C_{\text{src}}, C_{\text{tgt}}$) and bounding boxes. Guided by this plan, Region-Aware Routing Attention explicitly routes regional visual tokens within each box to their corresponding captions (showing only visual-to-text attention for simplicity). While illustrated with a single object, PreciseGen naturally scales to multi-object generation and editing. }
   % TODO: \cherry{since we are targeting both generation and editing, may revise the pipeline to include both in a more unified way. why source image has multi-color tokens? from reader's perspective, elements within same color are associated, such as the yellow in caption with yellow token. the region-aware is not clear here, how to map coordinates and the region-aware? see whether can combine fig.4 here to make the component concept consistent and clear}
   \label{fig:method1}
   \vspace{-10pt}
\end{figure*}

In this section, we detail the design of PreciseGen. We first outline the architecture of the base unified multimodal model (Sec.~\ref{subsec_3.1_base_model}).
We then introduce the Plan-and-Execute paradigm (Sec.~\ref{subsec_3.2_plan_and_execute}), which exploits the UMM's intrinsic comprehension to formulate an object-level plan to guide synthesis.
Finally, we propose two coarse-to-fine designs to execute this plan, Region-Aware Routing Attention and Boundary-Aligned RoPE (Sec.~\ref{subsec_3.3_plan_injection}), enforcing token-level localization and facilitating sub-token boundary alignment.

\subsection{Preliminary: Base Model}
\label{subsec_3.1_base_model}
PreciseGen builds upon SenseNova-U1~\cite{sensenova2026sensenovau1}, a native unified multimodal model (UMM) with a Mixture-of-Transformers (MoT) architecture for joint understanding and generation. Operating directly on raw inputs without visual encoders or variational autoencoders, it maps images into visual tokens via learnable patch-encoding layers and encodes text using the native tokenizer. Both modalities are projected into a shared $d$-dimensional space as a joint token sequence:
\begin{equation}
\mathbf{Z} = \operatorname{Concat}(\mathbf{T}, \mathbf{V}) \in \mathbb{R}^{(N_t+N_v)\times d},
\end{equation}
where $\mathbf{T} \in \mathbb{R}^{N_t \times d}$ and $\mathbf{V} \in \mathbb{R}^{N_v \times d}$ denote the $N_t$ textual and $N_v$ visual embeddings, respectively. Processing $\mathbf{Z}$ via unified self-attention enables understanding and generation to interact across all layers.

\subsection{Plan-and-Execute Paradigm}
\label{subsec_3.2_plan_and_execute}
Our method exploits the UMM's intrinsic comprehension through a Plan-and-Execute paradigm without relying on external models. In the planning stage, the understanding tower plans bounding boxes and detailed captions for the relevant objects. Specifically, as shown in Fig.~\ref{fig:method1}, given an editing instruction $C_\textrm{instr}$ and a source image $I_\textrm{src}$, the understanding tower first formulates a structured object-level plan $\mathcal{P}$ that specifies the source and target locations and captions for each target object to be modified:
\begin{equation}
  \mathcal{P} = \left\{ \left( C_\textrm{src}^i, C_\textrm{tgt}^i, B_\textrm{src}^i, B_\textrm{tgt}^i \right) \right\}_{i=1}^N,
\end{equation}
where $N$ denotes the number of planned objects, while $(C_\textrm{src}^i, C_\textrm{tgt}^i)$ and $(B_\textrm{src}^i, B_\textrm{tgt}^i)$ represent the source and target captions and bounding boxes for the $i$-th object, respectively. Notably, while image editing only plans for the specific objects undergoing modification, text-to-image generation (without $I_\textrm{src}$) plans for all individual objects in the scene, simplifying the plan to $\mathcal{P} = \{ ( C_\textrm{tgt}^i, B_\textrm{tgt}^i ) \}_{i=1}^N$. Subsequently, in the execution stage, the generation tower synthesizes the target image $I_\textrm{tgt}$ conditioned on the formulated plan $\mathcal{P}$ along with the initial inputs (detailed in Sec.~\ref{subsec_3.3_plan_injection}).

% \TODO： cherry{if we make such a statement, better show a small figure of existing common failure cases even from closed-source models.}
% \yiran{i agree with cherry. maybe show an example in the qualitative comparison or in the supp.}
% \yiran{i somehow feel the connection between the last paragraph and the next paragraph is vague. Last paragraph: UMMs are bad at transferring understanding to generation. Next paragraph: we should do "plan-and-execute". but why? why poor transferability between two towers could be fixed by "plan-and-execute"? maybe a smoother hypothesis is that the UMM generates an image by ``object/space grounding-and-generation'' (basically reasoning) in the ``latent space''; it lacks an explicit scaffold for validation and constraint. So, we propose to explicitly decouple ``reasoning'' and ``generation'', for better validation and control.}

% TODO: \cherry{can we add a small exp to count the statistics, saying for unified model, \% of generation is off but understanding part is accurate.}

\subsection{Fine-Grained Plan Execution in Generation}
\label{subsec_3.3_plan_injection}
Conditioning naively on $\mathcal{P}$ as a text prompt is insufficient, since the generation tower struggles to map raw numerical coordinates to precise spatial positioning~\cite{zhou2026metapoint}. To address this, we introduce two coarse-to-fine designs, \textit{Region-Aware Routing Attention} and \textit{Boundary-Aligned RoPE}, to enforce token-level localization and facilitate sub-token boundary alignment. Notably, both designs introduce no extra control modules or trainable parameters, incurring minimal overhead while preserving the base model's capabilities.

\noindent\textbf{Region-Aware Routing Attention.} Region-Aware Routing Attention routes each object caption solely to the visual tokens within its planned box while masking out others during joint attention, enforcing token-level localization. Meanwhile, this design prevents visual tokens from attending to unrelated object captions, thereby mitigating cross-object attribute mixing. Specifically, as shown in Fig.~\ref{fig:method1}, while the global instruction $C_\mathrm{instr}$ is accessible to all visual tokens, each object-level caption is restricted to visual tokens within its corresponding source or target bounding box. Formally, let $C_a^i$ denote the $i$-th object caption and $\mathcal{V}_a^i$ denote the set of visual tokens within its bounding box $B_a^i$ ($i \in \{1, \dots, N\}$, $a \in \{\mathrm{src}, \mathrm{tgt}\}$). The binary routing mask $M_{u,v} \in \{0, 1\}$ between a visual token $u$ and a text token $v$ is defined as:
\begin{equation}
\label{eq:Mask_u_v}
     M_{u,v} =
     \begin{cases}
         1, & \text{if } v \in C_\mathrm{instr}, \\
         1, & \text{if } v \in C_a^i \text{ and } u \in \mathcal{V}_a^i, \\
         0, & \text{otherwise}.
     \end{cases}
\end{equation}

\begin{figure}[!t]
  \centering
   \includegraphics[width=0.95\linewidth]{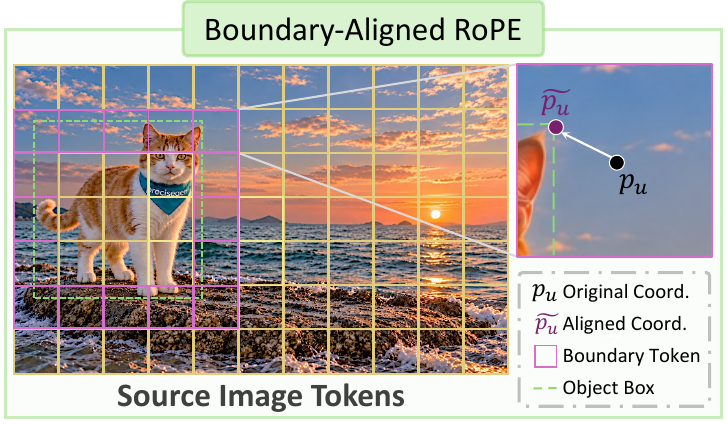}
   \vspace{-8pt}
   \caption{Boundary-Aligned RoPE Injection. Because boundary tokens (\textcolor[RGB]{185,80,180}{$\square$} purple boxes) intersecting the object box (\textcolor[RGB]{90,190,90}{\textbf{--\,--}} green dashed line) contain both object and background pixels, coarse patch-level attention cannot tell where the exact object edge lies. To inject precise pixel-level boundary guidance, we shift their RoPE coordinates during region-caption attention from the default patch center $p_u$ to the exact box boundary $\tilde{p}_u$ (zoomed-in view).} 
   \label{fig:rope}
   \vspace{-15pt}
\end{figure}

\noindent\textbf{Boundary-Aligned RoPE.} 
As illustrated in Fig.~\ref{fig:rope}, since visual tokens are spatially downsampled from pixel patches, boundary visual tokens $\partial\mathcal{V}_a^i \subset \mathcal{V}_a^i$ (purple squares) along the box edges (green dashed lines) cover pixels both inside and outside the box. Consequently, relying solely on token-level routing cannot resolve this inherent sub-patch ambiguity to convey exact boundary locations. To inject continuous box-boundary information for sub-token boundary alignment, we propose Boundary-Aligned RoPE. 

By default, each visual token $u$ uses its discrete 2D patch index $p_u = (h_u, w_u)$ as its RoPE coordinate. Whenever a boundary visual token $u \in \partial\mathcal{V}_a^i$ attends to its corresponding object caption $C_a^i$, we dynamically shift this visual token's coordinate from $p_u$ to the exact box boundary $\tilde{p}_u$, while retaining $p_u$ when $u$ interacts with other visual or global text tokens. Given a bounding box $B_a^i$ spanning $[h_{\min}, h_{\max}] \times [w_{\min}, w_{\max}]$, we compute the boundary-aligned coordinate $\tilde{p}_u = (\tilde{h}_u, \tilde{w}_u)$ for each $u \in \partial\mathcal{V}_a^i$ via axis-wise boundary snapping. Specifically, if patch $u$ intersects a horizontal (top/bottom) edge, we snap $\tilde{h}_u$ to $h_{\min}$ or $h_{\max}$, while for a vertical (left/right) edge intersection, we snap $\tilde{w}_u$ to $w_{\min}$ or $w_{\max}$, leaving any non-intersected dimension unchanged at $h_u$ or $w_u$. Consequently, side tokens shift along a single axis orthogonal to the intersected edge, whereas corner tokens intersecting two edges shift along both axes, \textit{e.g.}, the top-right token in Fig.~\ref{fig:rope} shifting from $p_u$ to $\tilde{p}_u = (h_{\min}, w_{\max})$. 
Formally, let $\bar{q}_u$ denote the query of visual token $u$ before applying RoPE, and $R(\cdot)$ denote the rotary position embedding:

\begin{equation}
  q_u = R(p_u)\bar{q}_u, \qquad \tilde{q}_u = R(\tilde{p}_u)\bar{q}_u.
\end{equation}
The attention logit $S_{u,v}$ between visual token $u$ and token $v$ is then computed as:
\begin{equation}
\label{eq:S_u_v}
  S_{u,v} = 
  \begin{cases}
    \dfrac{\tilde{q}_u^\top k_v}{\sqrt{d}}, & \text{if } u \in \partial\mathcal{V}_a^i \text{ and } v \in C_a^i, \\[6pt]
    \dfrac{q_u^\top k_v}{\sqrt{d}}, & \text{otherwise},
  \end{cases}
\end{equation}
where $k_v$ denotes the key of token $v$ and $d$ is the head dimension, with text tokens' RoPE kept unchanged throughout. The attention logits $S_{u,v}$ are masked by $M_{u,v}$ and normalized via softmax to aggregate the value vectors.

\section{PreciseGen360K Dataset}
\label{sec:precisegen360k}
\begin{figure}[!t]
  \centering
   \includegraphics[width=1.0\linewidth]{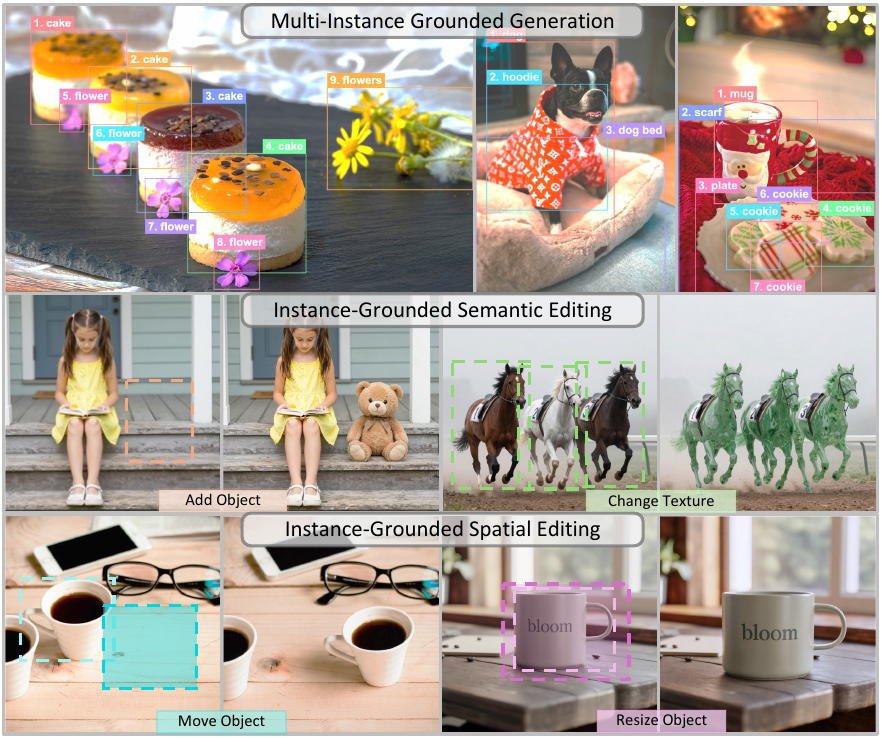}
   \vspace{-20pt}
   \caption{Examples from the PreciseGen360K Dataset.}
   \label{fig:dataset}
   \vspace{-15pt}
\end{figure}

Existing datasets~\cite{ma2026finet2i,shi2026ConsistCompose,cui2026conceptedit} lack detailed object-level annotations and accurate spatial editing pairs.
To support training, we construct PreciseGen360K, a high-quality dataset of 360K samples providing bounding boxes and captions for individual objects in generation and pre-/post-edit modified objects in editing (Fig.~\ref{fig:dataset}). Built upon the real-image subset of Fine-T2I~\cite{ma2026finet2i} and ConceptEdit~\cite{cui2026conceptedit}, we leverage Qwen3.8-27B~\cite{qwen38} for quality filtering, spatial editing planning, and annotation across four complementary tasks:
1) \textit{Multi-Instance Grounded Generation} (108K samples) filters Fine-T2I for multi-object scenes, annotating each distinct instance alongside an object-level caption.
2) \textit{Instance-Grounded Semantic Editing} (203K pairs) first filters ConceptEdit for localized semantic edits (\textit{e.g.}, object addition, replacement, and attribute changes) by discarding global manipulations, poor instruction adherence, identity drift, and background artifacts, and then annotates the pre- and post-edit instances.
3) \textit{Instance-Grounded Spatial Editing} (11K pairs): Using Fine-T2I images as the source, we employ Qwen3.8-27B to generate physically plausible spatial editing instructions, followed by GPT-Image-2.5 to synthesize the edited images. Since the synthesized outputs may deviate from the intended layouts, we re-annotate their boxes and instructions to ensure accurate annotations.
4) \textit{General Text-to-Image Generation} (38K samples) retains the unannotated Fine-T2I images to preserve general synthesis priors. See the Supp. for more details.

% : 1) \textit{Multi-Instance Grounded Generation}; 2) \textit{Instance-Grounded Semantic Editing} across attributes and entities, such as texture changes and object addition; and 3) \textit{Instance-Grounded Spatial Editing} for geometric adjustments including object relocation and resizing
\section{Experiments}
\subsection{Experiment Setup}
\label{sec.5.1.exp_setup}

\begin{table*}[!t]
\centering
\caption{Quantitative results for fine-grained multi-object generation on COCO-MIG~\cite{zhou2024migc} and LayoutSAM-Eval~\cite{zhang2025creatilayout}. ISR, IR, and IS denote Instance Success Rate, Image Reward, and Inception Score, respectively. Best performance is \textbf{bold} and second-best is \underline{underlined}.}
\vspace{-8pt}
\label{tab:cocomig_layoutsam}
\begingroup
\setlength{\tabcolsep}{4pt}
\renewcommand{\arraystretch}{1.05}
\setlength{\aboverulesep}{1pt}
\setlength{\belowrulesep}{1pt}
\resizebox{\textwidth}{!}{%
\begin{tabular}{l ccccc | cccc ccccc}
\toprule
\multirow{3}{*}{Method}
& \multicolumn{5}{c|}{COCO-MIG}
& \multicolumn{9}{c}{LayoutSAM-Eval} \\
\cmidrule(lr){2-6}
\cmidrule(lr){7-15}

& \multirow{2}{*}{%
  \begin{tabular}[c]{@{}c@{}}
    Success\\
    Rate(\%)
  \end{tabular}\,$\uparrow$%
}
& \multirow{2}{*}{%
  \begin{tabular}[c]{@{}c@{}}
    ISR\\
    Avg.(\%)
  \end{tabular}\,$\uparrow$%
}
& \multirow{2}{*}{%
  \begin{tabular}[c]{@{}c@{}}
    mIoU\\
    Avg.
  \end{tabular}\,$\uparrow$%
}
& \multirow{2}{*}{%
  \begin{tabular}[c]{@{}c@{}}
    Global\\
    CLIP
  \end{tabular}\,$\uparrow$%
}
& \multirow{2}{*}{%
  \begin{tabular}[c]{@{}c@{}}
    Local\\
    CLIP
  \end{tabular}\,$\uparrow$%
}
& \multicolumn{4}{c}{Region-wise Quality}
& \multicolumn{5}{c}{Global Quality} \\[-1.5pt]
\cmidrule(lr){7-10}
\cmidrule(lr){11-15}

& & & & &
& Spatial $\uparrow$
& Color $\uparrow$
& Texture $\uparrow$
& Shape $\uparrow$
& IR $\uparrow$
& Pick $\uparrow$
& CLIP $\uparrow$
& FID $\downarrow$
& IS $\uparrow$ \\
\midrule

GLIGEN~\cite{li2023gligen} & 4.00 & 28.19 & 25.87 & 25.56 & 21.09
& 79.83 & 53.88 & 58.49 & 56.78 & 3.76 & 21.25 & 27.69 & 24.97 & \textbf{21.43} \\

ReCo~\cite{yang2023reco} & 12.88 & 50.50 & 44.58 & 25.69 & 22.47
& 77.30 & 47.11 & 49.87 & 47.30 & -85.61 & 20.16 & 23.62 & 31.01 & 19.12 \\

MIGC~\cite{zhou2024migc} & 27.25 & 65.94 & 56.49 & 26.17 & 21.47
& 91.92 & 64.53 & 68.21 & 66.71 & -15.27 & 21.17 & 26.27 & 27.01 & 20.16 \\

MS-Diffusion~\cite{wang2025ms} & 4.63 & 28.47 & 35.07 & 25.61 & 20.41
& 82.73 & 60.45 & 63.69 & 62.59 & 6.62 & 21.67 & 25.89 & 23.33 & 18.43 \\

InstanceDiffusion~\cite{wang2024instancediffusion} & 22.25 & 60.06 & 54.46 & 26.28 & \underline{22.54}
& 90.05 & 61.27 & 66.92 & 65.29 & -8.43 & 20.76 & 27.12 & 31.26 & 17.54 \\

LAMIC~\cite{chen2025lamic} & 1.88 & 13.41 & 23.24 & 25.12 & 19.05
& 78.01 & 59.74 & 61.16 & 59.91 & 59.17 & 22.31 & 27.03 & 21.44 & 20.90 \\

3DIS~\cite{zhou20243dis} & 28.38 & 64.56 & 57.56 & 25.12 & 20.81
& 90.98 & 69.29 & 72.56 & 71.32 & 42.28 & 21.94 & 27.59 & 22.06 & 19.20 \\

EliGen~\cite{zhang2025eligen} & 27.25 & 63.69 & 59.01 & 25.31 & 20.40
& 94.79 & 70.40 & 73.40 & 73.38 & 67.54 & 21.91 & 26.99 & 30.63 & 17.46 \\

CreatiLayout~\cite{zhang2025creatilayout} & 30.63 & 66.19 & 59.41 & 25.55 & 20.86
& \underline{96.19} & 77.67 & 80.64 & 80.21 & 75.28 & 22.38 & \underline{28.54} & 21.32 & 20.23 \\

ContextGen~\cite{xu2026contextgen} & 28.88 & 65.09 & 60.81 & 26.41 & 21.72
& 82.92 & 64.29 & 67.27 & 65.79 & 20.99 & 21.39 & 26.17 & 27.00 & 17.39 \\

ConsistCompose~\cite{shi2026ConsistCompose} & 35.25 & 74.00 & \underline{69.84} & 26.47 & 22.40
& 92.78 & \underline{84.92} & \underline{87.81} & \underline{87.17} & 56.54 & 21.64 & 27.32 & \underline{16.96} & 19.21 \\

MetaPoint$^{\dagger}$~\cite{zhou2026metapoint} & \underline{38.12} & \underline{81.75} & 69.82 & \underline{27.81} & 19.27
& 82.05 & 73.25 & 75.24 & 74.40 & \underline{76.76}  & \underline{22.54} & 28.43 &  17.48& \underline{21.32} \\

\midrule

Ours & \textbf{53.12} & \textbf{87.91} & \textbf{82.48} & \textbf{28.23} & \textbf{22.66}
& \textbf{97.25} & \textbf{92.65} & \textbf{95.05} & \textbf{94.66} & \textbf{76.91} & \textbf{22.89} & \textbf{28.68} & \textbf{16.60} & 20.41 \\

\bottomrule
\end{tabular}%
}
\vspace{-8pt}
\endgroup
\end{table*}

\begin{figure*}[!t]
  \centering
   \includegraphics[width=1.0\linewidth]{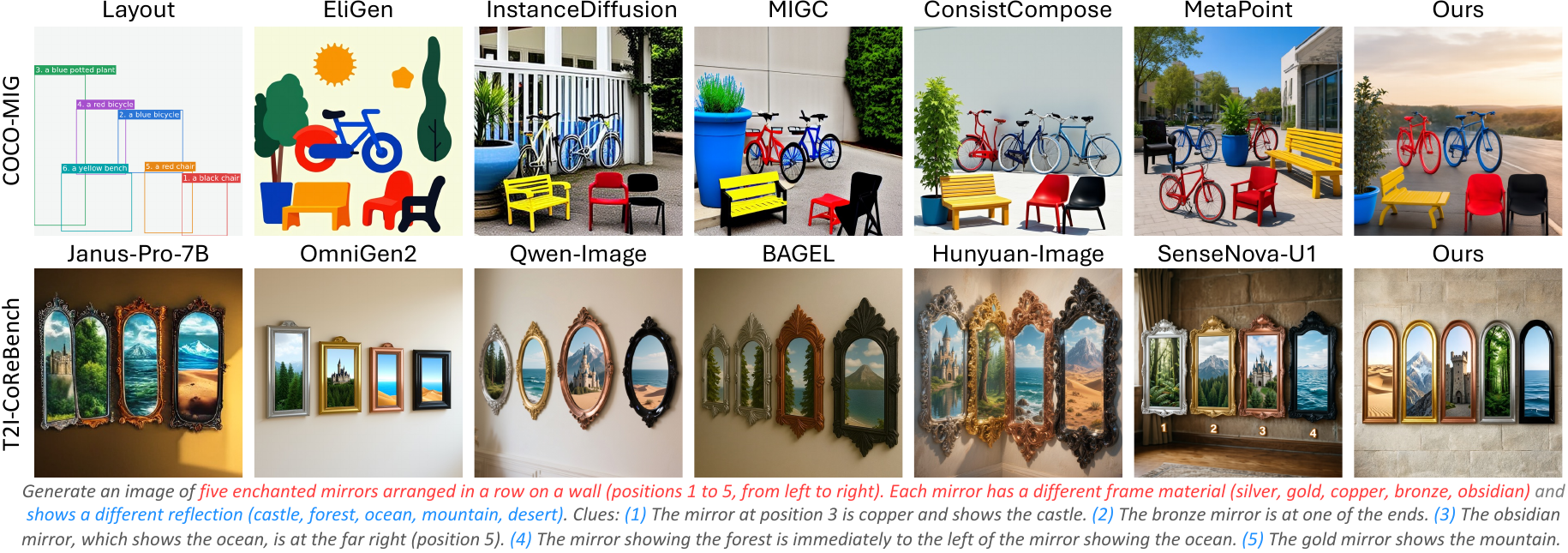}
    \vspace{-21pt}
   \caption{Qualitative comparisons for layout-to-image on COCO-MIG~\cite{zhou2024migc} and complex text-to-image on T2I-CoReBench~\cite{li2026t2icorebench}. In the bottom row, all baselines generate only four mirrors, whereas ours accurately renders all five with matched reflections.}
   \label{fig:cocomig}
    \vspace{-15pt}
   
\end{figure*}

\noindent\textbf{Implementation Details.} Built upon SenseNova-U1~\cite{sensenova2026sensenovau1}, PreciseGen is trained on PreciseGen360K (Sec.~\ref{sec:precisegen360k}) for 3,000 steps across 32 NVIDIA A100 GPUs. We optimize only the MoT generation branch and flow-matching modules using AdamW with a learning rate of $1 \times 10^{-5}$. Training iterations are allocated as 45\% multi-instance grounded generation, 45\% image editing, and 10\% standard text-to-image synthesis to preserve general generation capabilities. The implementation of our two plan injection mechanisms is further optimized for efficiency (detailed in Supp.\ Sec.~\ref{sec:supp_impl}).

\noindent\textbf{Evaluation Metrics and Benchmarks.} 
We evaluate PreciseGen across four key dimensions: 
1) \textit{Fine-grained multi-object generation}: On COCO-MIG~\cite{zhou2024migc}, we assess instance-level layout and attribute control via Success Rate (SR) and average Instance Success Rate (ISR Avg.) for generation accuracy, average mIoU for spatial alignment, and Global/Local CLIP~\cite{clip2021} for text-image consistency. On LayoutSAM-Eval~\cite{zhang2025creatilayout}, MiniCPM-V-2.6~\cite{yao2024minicpm} scores spatial, color, texture, and shape adherence, while ImageReward (IR)~\cite{xu2023imagereward}, PickScore~\cite{kirstain2023pickscore}, CLIP Score~\cite{clip2021}, FID~\cite{heusel2017fid}, and Inception Score (IS)~\cite{salimans2016IS} measure global quality and text alignment. 
2) \textit{Compositional reasoning and generation}: On T2I-CoReBench~\cite{li2026t2icorebench}, we assess compositional generation under high-density prompts across Multi-Instance, Multi-Attribute, Multi-Relation, Text Rendering, and composition mean accuracy. 
3) \textit{Fine-grained spatial and referring editing}: On SpatialEdit-Bench~\cite{xiao2026spatialedit}, we evaluate object-level spatial manipulation via target-box $\text{IoU}$, Object Consistency Score ($S_{\text{oc}}$) for identity and background preservation, and Moving Score ($\text{MS}$) for spatial control and visual quality. On RefEdit-Bench~\cite{refedit}, we test multi-object referring edits across Easy and Hard splits using Semantic Consistency ($\text{SC}$), Perceptual Quality ($\text{PQ}$), and Overall Score ($\text{O}$). 
4) \textit{General instruction-based editing}: We report nine Basic-Edit tasks, their average, and compound Understanding-Grounding-Editing (UGE) on ImgEdit-Bench~\cite{ye2026imgedit}.
% , scored 1--5 by GPT-4o~\cite{hurst2024gpt-4o} on instruction adherence, editing quality, and detail preservation

\subsection{Comparisons with State-of-the-Art Methods}

\subsubsection{Compositional Image Generation Results}
\noindent\textbf{Baselines.} For fine-grained spatial controllability, we compare with traditional layout-to-image models GLIGEN~\cite{li2023gligen}, ReCo~\cite{yang2023reco}, 3DIS~\cite{zhou20243dis}, MIGC~\cite{zhou2024migc}, and EliGen~\cite{zhang2025eligen}, multi-subject layout models MS-Diffusion~\cite{wang2025ms}, LAMIC~\cite{chen2025lamic}, and ContextGen~\cite{xu2026contextgen}, and spatially controllable unified models ConsistCompose~\cite{shi2026ConsistCompose} and MetaPoint$^{\dagger}$~\cite{zhou2026metapoint}. As MetaPoint is not open-source, $^{\dagger}$ denotes our re-implementation on PreciseGen's base model and data. For complex compositional reasoning, we benchmark against text-encoder-based FLUX.1-Krea-dev~\cite{flux1kreadev2025}, VLM-encoder-based OmniGen2~\cite{wu2025omnigen2}, DeepGen1.0~\cite{wang2026deepgen}, and Qwen-Image~\cite{wu2025qwenimagetechnicalreport}, and unified multimodal models Janus-Pro-7B~\cite{chen2025janus}, BAGEL~\cite{deng2025bagel}, HunyuanImage-3.0~\cite{cao2025hunyuanimage}, and SenseNova-U1-8B~\cite{sensenova2026sensenovau1}.

\begin{figure*}[!t]
  \centering
   \includegraphics[width=1.0\linewidth]{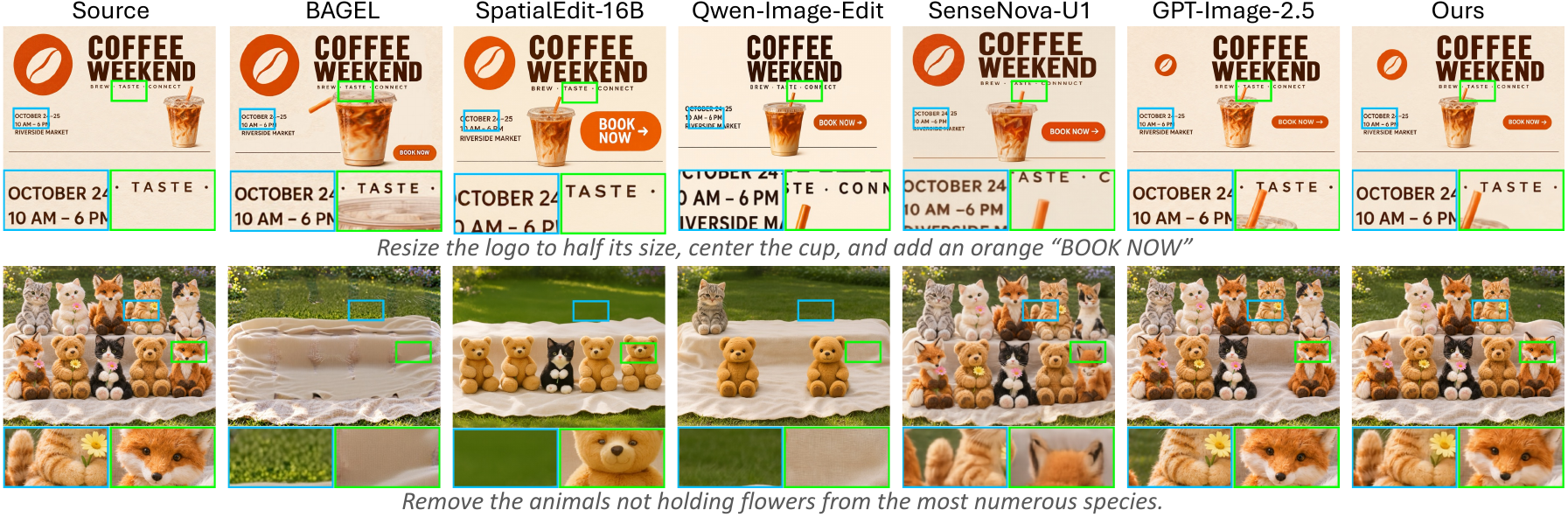}
   \vspace{-21pt}
   \caption{Qualitative Comparison for Fine-grained Image Editing Tasks. Zoomed-in boxes highlight background text (top) and flower-holding animals (bottom) that should remain unchanged. Only our method executes edits precisely while keeping these details intact.}
   \label{fig:editing_case}
   \vspace{-16pt}
\end{figure*}

\noindent\textbf{Quantitative Results.} As shown in Table~\ref{tab:cocomig_layoutsam}, PreciseGen achieves the highest scores across major metrics on COCO-MIG~\cite{zhou2024migc}, outperforming the second-best method in Success Rate and average mIoU, and leads in all region-wise and most global metrics on LayoutSAM-Eval~\cite{zhang2025creatilayout}. This confirms that our coarse-to-fine mechanisms effectively enhance fine-grained spatial controllability while preserving global quality. Furthermore, as shown in Table~\ref{tab:t2i_corebench_composition}, our method attains the best performance on T2I-CoReBench~\cite{li2026t2icorebench}, validating its effectiveness in compositional generation. Our method also significantly boosts BAGEL~\cite{deng2025bagel} across all dimensions, demonstrating strong generalizability to different base UMMs.

\begin{table}[!t]
\centering
\caption{Quantitative results for compositional generation on T2I-CoReBench~\cite{li2026t2icorebench}. The best performance is \textbf{bold}, and the second-best results are indicated with an \underline{underline}.}
\vspace{-8pt}
\label{tab:t2i_corebench_composition}
\resizebox{\columnwidth}{!}{%
\begin{tabular}{lccccc}
\toprule
Model
& \begin{tabular}[c]{@{}c@{}}Multi\\Instance\end{tabular}\,$\uparrow$
& \begin{tabular}[c]{@{}c@{}}Multi\\Attribute\end{tabular}\,$\uparrow$
& \begin{tabular}[c]{@{}c@{}}Multi\\Relation\end{tabular}\,$\uparrow$
& \begin{tabular}[c]{@{}c@{}}Text\\Rendering\end{tabular}\,$\uparrow$
& Mean $\uparrow$ \\
\midrule
Janus-Pro-7B~\cite{chen2025janus}
& 53.5 & 60.2 & 41.3 & 4.1 & 39.8 \\

BAGEL~\cite{deng2025bagel}
& 57.7 & 60.8 & 37.8 & 2.2 & 39.6 \\

OmniGen2~\cite{wu2025omnigen2}
& 67.9 & 64.1 & 48.3 & 19.2 & 49.9 \\

FLUX.1-Krea-dev~\cite{flux1kreadev2025}
& 70.7 & 71.1 & 53.2 & 28.9 & 56.0 \\

DeepGen 1.0~\cite{wang2026deepgen}
& 76.4 & 75.6 & 58.5 & 23.2 & 58.4 \\

Qwen-Image~\cite{wu2025qwenimagetechnicalreport}
& 81.4 & 79.6 & 65.6 & 85.5 & 78.0 \\

HunyuanImage-3.0~\cite{cao2025hunyuanimage}
& 84.9 & 81.2 & 63.7 & 85.7 & 78.9 \\

SenseNova-U1-8B~\cite{sensenova2026sensenovau1}
& \underline{87.6} & \underline{84.3} & \underline{69.9}
& \underline{89.5} & \underline{82.8} \\

\midrule
BAGEL + Ours
& 67.1 & 72.4 & 55.9 & 11.4 & 51.7 \\

\textcolor{deltablue}{\textit{vs. BAGEL}}
& \textcolor{deltablue}{$+9.4$}
& \textcolor{deltablue}{$+11.6$}
& \textcolor{deltablue}{$+18.1$}
& \textcolor{deltablue}{$+9.2$}
& \textcolor{deltablue}{$+12.1$} \\

Ours
& \textbf{88.4} & \textbf{84.7} & \textbf{75.2}
& \textbf{92.3} & \textbf{85.2} \\

\textcolor{deltablue}{\textit{vs. SenseNova-U1-8B}}
& \textcolor{deltablue}{$+0.8$}
& \textcolor{deltablue}{$+0.4$}
& \textcolor{deltablue}{$+5.3$}
& \textcolor{deltablue}{$+2.8$}
& \textcolor{deltablue}{$+2.4$} \\

\bottomrule
\end{tabular}%
   }
\vspace{-16pt}
\end{table}

\noindent\textbf{Qualitative Results.}
As shown in Fig.~\ref{fig:cocomig} (top), our method accurately follows the bounding box layout and preserves fine-grained attributes, whereas InstanceDiffusion~\cite{wang2024instancediffusion} and MIGC~\cite{zhou2024migc} suffer from visual artifacts on the bicycles and overlapping chairs, and ConsistCompose~\cite{shi2026ConsistCompose} and MetaPoint~\cite{zhou2026metapoint} erroneously produce an extra bicycle. In the bottom row, our method faithfully synthesizes the target objects under complex instructions, while all baselines fail to generate the correct number of instances, with SenseNova-U1-8B~\cite{sensenova2026sensenovau1} even yielding floating, unrealistic objects.

\begin{table}[!t]
\centering
\caption{Quantitative results for fine-grained spatial and referring editing on SpatialEdit-Bench~\cite{xiao2026spatialedit} and RefEdit-Bench~\cite{refedit}. $S_{\mathrm{oc}}$ and MS denote Object Consistency and Moving Score on SpatialEdit-Bench, while SC, PQ, and O denote Semantic Consistency, Perceptual Quality, and Overall Score on RefEdit-Bench. The best performance is \textbf{bold} and the second-best is \underline{underlined}.}
\vspace{-8pt}
\label{tab:spatial_ref_edit}
\begingroup
\setlength{\tabcolsep}{3pt}
\renewcommand{\arraystretch}{1.05}
\setlength{\aboverulesep}{1pt}
\setlength{\belowrulesep}{1pt}
\resizebox{\columnwidth}{!}{%
\begin{tabular}{l ccc | ccc ccc}
\toprule
\multirow{3}{*}{Method}
& \multicolumn{3}{c|}{SpatialEdit-Bench}
& \multicolumn{6}{c}{RefEdit-Bench} \\
\cmidrule(lr){2-4}
\cmidrule(lr){5-10}

& \multirow{2}{*}{IoU $\uparrow$}
& \multirow{2}{*}{$S_{\mathrm{oc}}$ $\uparrow$}
& \multirow{2}{*}{MS $\uparrow$}
& \multicolumn{3}{c}{Easy}
& \multicolumn{3}{c}{Hard} \\
\cmidrule(lr){5-7}
\cmidrule(lr){8-10}

& & &
& SC $\uparrow$
& PQ $\uparrow$
& O $\uparrow$
& SC $\uparrow$
& PQ $\uparrow$
& O $\uparrow$ \\
\midrule

UltraEdit~\cite{zhao2024ultraedit}
& 0.029 & 0.037 & 0.012
& 3.87 & 6.27 & 3.45
& 3.61 & 6.03 & 3.20 \\

ICEdit~\cite{zhang2025icedit}
& 0.052 & 0.050 & 0.022
& 5.99 & 6.41 & 5.27
& 4.34 & 6.69 & 3.78 \\

Step1X-Edit~\cite{liu2025step1x-edit}
& 0.031 & 0.118 & 0.031
& 7.31 & 6.39 & 6.28
& 5.63 & 6.18 & 4.96 \\

UniWorld-V1~\cite{lin2025uniworld}
& 0.021 & 0.051 & 0.014
& 5.22 & 6.44 & 4.47
& 4.32 & 6.53 & 3.98 \\

BAGEL~\cite{deng2025bagel}
& 0.039 & 0.175 & 0.051
& 8.08 & 7.15 & 7.26
& 6.55 & 7.54 & 6.08 \\

OmniGen2~\cite{wu2025omnigen2}
& 0.013 & 0.061 & 0.010
& 6.39 & 6.76 & 5.61
& 4.76 & 6.77 & 4.20 \\

FLUX-Kontext~\cite{labs2025flux}
& 0.115 & 0.191 & 0.094
& 6.80 & 7.45 & 6.32
& 5.82 & 7.55 & 5.36 \\

SpatialEdit-16B~\cite{xiao2026spatialedit}
& \underline{0.804} & \underline{0.644} & \underline{0.661}
& \underline{8.33} & \underline{7.71} & \underline{7.77}
& 7.47 & \underline{7.66} & \underline{7.03} \\

Qwen-Image-Edit~\cite{wu2025qwenimagetechnicalreport}
& 0.056 & 0.293 & 0.076
& 8.27 & \textbf{7.80} & 7.73
& 7.27 & 7.60 & 6.76 \\

SenseNova-U1-8B~\cite{sensenova2026sensenovau1}
& 0.176 & 0.412 & 0.195
& 7.95 & 5.69 & 6.51
& \underline{7.49} & 5.48 & 5.93 \\

\midrule
BAGEL + Ours
& 0.713 & 0.592 & 0.558
& 8.17 & 7.21 & 7.46
& 7.33 & 7.63 & 6.86 \\

\textcolor{deltablue}{\textit{vs. BAGEL}}
& \textcolor{deltablue}{$+0.674$}
& \textcolor{deltablue}{$+0.417$}
& \textcolor{deltablue}{$+0.507$}
& \textcolor{deltablue}{$+0.09$}
& \textcolor{deltablue}{$+0.06$}
& \textcolor{deltablue}{$+0.20$}
& \textcolor{deltablue}{$+0.78$}
& \textcolor{deltablue}{$+0.09$}
& \textcolor{deltablue}{$+0.78$} \\

SenseNova-U1-8B + Ours
& \textbf{0.826} & \textbf{0.647} & \textbf{0.693}
& \textbf{8.59} & 7.25 & \textbf{7.78}
& \textbf{8.27} & \textbf{7.69} & \textbf{7.52} \\

\textcolor{deltablue}{\textit{vs. SenseNova-U1-8B}}
& \textcolor{deltablue}{$+0.650$}
& \textcolor{deltablue}{$+0.235$}
& \textcolor{deltablue}{$+0.498$}
& \textcolor{deltablue}{$+0.64$}
& \textcolor{deltablue}{$+1.56$}
& \textcolor{deltablue}{$+1.27$}
& \textcolor{deltablue}{$+0.78$}
& \textcolor{deltablue}{$+2.21$}
& \textcolor{deltablue}{$+1.59$} \\

\bottomrule
\end{tabular}%
}
\endgroup
\vspace{-15pt}
\end{table}

\begin{table*}[!t]
\centering
\caption{Quantitative results on ImgEdit-Bench~\cite{ye2026imgedit}. UGE denotes the Understanding-Grounding-Editing subset. The best performance is \textbf{bold} and the second-best is \underline{underlined}. Numbers in \textcolor{deltablue}{blue} indicate performance gains over our base model SenseNova-U1-8B~\cite{sensenova2026sensenovau1}.}
\vspace{-8pt}
\label{tab:imgedit}
\resizebox{\textwidth}{!}{%
\begin{tabular}{l *{11}{c}}
\toprule
Method
& Add $\uparrow$
& Remove $\uparrow$
& Replace $\uparrow$
& Alter $\uparrow$
& Action $\uparrow$
& Style $\uparrow$
& Background $\uparrow$
& Extract $\uparrow$
& Hybrid $\uparrow$
& Avg. $\uparrow$
& UGE $\uparrow$ \\
\midrule
UltraEdit~\cite{zhao2024ultraedit}
& 3.57 & 1.74 & 2.79 & 2.92 & 3.29 & 3.54 & 3.14 & 2.10 & 1.62 & 2.75 & 1.98 \\

ICEdit~\cite{zhang2025icedit}
& 3.54 & 3.11 & 3.26 & 3.61 & 3.34 & 3.76 & 3.05 & 1.65 & 2.00 & 3.03 & 2.77 \\

Step1X-Edit~\cite{liu2025step1x-edit}
& 4.07 & 2.93 & 3.73 & 3.64 & 3.18
& \underline{4.55} & 3.45 & 1.85 & 2.59 & 3.33 & 3.06 \\

UniWorld-V1~\cite{lin2025uniworld}
& 4.10 & 3.61 & 3.63 & 4.10 & 3.12 & 4.24 & 3.13 & 2.34 & 2.72 & 3.44 & 2.94 \\

SpatialEdit-16B~\cite{xiao2026spatialedit}
& 4.33 & \underline{4.14} & 4.22 & 4.04 & 4.07
& 4.18 & 4.02 & 3.60 & \textbf{3.98} & 4.06 & 4.28 \\

BAGEL~\cite{deng2025bagel}
& 3.60 & 2.57 & 3.46 & 3.65 & 4.33 & 4.14 & 3.21 & 1.77 & 2.90 & 3.29 & 3.21 \\

OmniGen2~\cite{wu2025omnigen2}
& 3.59 & 2.77 & 3.76 & 3.52 & 4.44 & 4.47 & 3.73 & 1.99 & 2.58 & 3.43 & 2.64 \\

FLUX-Kontext~\cite{labs2025flux}
& 4.26 & 3.20 & 4.36 & 3.94 & \underline{4.50}
& 4.40 & \underline{4.12} & 2.23 & 2.84 & 3.76 & 3.79 \\

Qwen-Image-Edit~\cite{wu2025qwenimagetechnicalreport}
& \textbf{4.63} & \underline{4.14} & \underline{4.61}
& \textbf{4.53} & \textbf{4.84} & \textbf{4.71}
& \textbf{4.45} & \textbf{4.04} & \underline{3.84}
& \textbf{4.42} & \textbf{4.43} \\

SenseNova-U1-8B~\cite{sensenova2026sensenovau1}
& 4.07 & 3.72 & 4.59 & 3.96 & 4.21
& 4.31 & 4.04 & 3.23 & 3.10 & 3.92 & 3.79 \\

\midrule
PreciseGen (Ours)
& \underline{4.41} & \textbf{4.21} & \textbf{4.72}
& \underline{4.12} & 4.33 & 4.46
& \underline{4.12} & \underline{3.65} & 3.41
& \underline{4.16} & \underline{4.31} \\

\textcolor{deltablue}{\textit{vs. SenseNova-U1-8B}}
& \textcolor{deltablue}{$+0.34$}
& \textcolor{deltablue}{$+0.49$}
& \textcolor{deltablue}{$+0.13$}
& \textcolor{deltablue}{$+0.16$}
& \textcolor{deltablue}{$+0.12$}
& \textcolor{deltablue}{$+0.15$}
& \textcolor{deltablue}{$+0.08$}
& \textcolor{deltablue}{$+0.42$}
& \textcolor{deltablue}{$+0.31$}
& \textcolor{deltablue}{$+0.24$}
& \textcolor{deltablue}{$+0.52$} \\

\bottomrule
\end{tabular}%
}
\vspace{-16pt}
\end{table*}

\begin{table}[!t]
\centering
\caption{Ablation Study on Reasoning and Planning Strategies on T2I-CoReBench~\cite{li2026t2icorebench}.}
\vspace{-10pt}
\label{tab:object_level_plan_ablation}
\resizebox{\columnwidth}{!}{%
\begin{tabular}{lccccc}
\toprule
Reasoning Strategy
& \begin{tabular}[c]{@{}c@{}}Multi\\Instance\end{tabular}\,$\uparrow$
& \begin{tabular}[c]{@{}c@{}}Multi\\Attribute\end{tabular}\,$\uparrow$
& \begin{tabular}[c]{@{}c@{}}Multi\\Relation\end{tabular}\,$\uparrow$
& \begin{tabular}[c]{@{}c@{}}Text\\Rendering\end{tabular}\,$\uparrow$
& Mean $\uparrow$ \\
\midrule

No Thinking (Base Model)
& 87.6 & 84.3 & 69.9 & 89.5 & 82.8 \\

Native Thinking
& 87.9 & 84.7 & 71.6 & 89.8 & 83.5 \\

Plan as Prompt Enhancement
& 86.4 & 83.2 & 72.1 & 89.9  & 82.9 \\

\midrule
Object-Level Plan (Ours)
& \textbf{88.4 }& 84.7 & 75.2
& 92.3 & 85.2 \\
External Thinking (GPT 5.6 Sol)
& 88.2 & \textbf{85.2} &\textbf{ 78.1 }& \textbf{93.8} & \textbf{86.3} \\
\bottomrule
\end{tabular}%
}
\vspace{-15pt}
\end{table}

\subsubsection{Precise and General Image Editing Results}
\noindent\textbf{Baselines.} For fine-grained and general image editing, we compare against text-encoder-based models FLUX-Kontext~\cite{labs2025flux}, ICEdit~\cite{zhang2025icedit}, and UltraEdit~\cite{zhao2024ultraedit}, VLM-based models Step1X-Edit~\cite{liu2025step1x-edit}, UniWorld-V1~\cite{lin2025uniworld}, OmniGen2~\cite{wu2025omnigen2}, and Qwen-Image-Edit~\cite{wu2025qwenimagetechnicalreport}, unified multimodal models BAGEL~\cite{deng2025bagel} and SenseNova-U1-8B~\cite{sensenova2026sensenovau1}, and the spatially specialized model SpatialEdit-16B~\cite{xiao2026spatialedit}.

\noindent\textbf{Quantitative Results.} As shown in Table~\ref{tab:spatial_ref_edit}, our method achieves the best performance across all metrics on SpatialEdit-Bench~\cite{xiao2026spatialedit}, outperforming the 16B specialist SpatialEdit-16B~\cite{xiao2026spatialedit}. On RefEdit-Bench~\cite{refedit}, PreciseGen attains the highest Overall Score on both the Easy and Hard splits and ranks first across all metrics on the Hard split, demonstrating superior referring reasoning among similar distractors and robust object consistency. Furthermore, as shown in Table~\ref{tab:imgedit}, our method consistently outperforms the base model across most subtasks with notable gains on the complex-reasoning UGE subset, validating that PreciseGen achieves precise spatial control without compromising general editing capabilities. Our method also generalizes well to BAGEL~\cite{deng2025bagel} with substantial improvements.

\noindent\textbf{Qualitative Results.}
As shown in the top row of Fig.~\ref{fig:editing_case} for multi-instruction spatial editing, BAGEL~\cite{deng2025bagel}, SpatialEdit-16B~\cite{xiao2026spatialedit}, and SenseNova-U1~\cite{sensenova2026sensenovau1} fail to resize the logo, whereas Qwen-Image-Edit~\cite{wu2025qwenimagetechnicalreport} erroneously removes it and GPT-Image-2.5~\cite{openai2026gptimage25sunburst} over-shrinks it below the target half-size. While several baselines also distort or shift unedited text (zoomed-in boxes), our method accurately resizes the logo, and centers the cup without disturbing surrounding text.
In the bottom row for reasoning-driven removal, all baselines misidentify the target animals and alter unedited regions, with GPT-Image-2.5 even erasing the kitten's tail (blue box).
In contrast, our approach precisely removes the specified instances while preserving non-target details.

\subsection{Ablation Studies} 
\noindent\textbf{Ablation on the Object-Level Plan.} Table~\ref{tab:object_level_plan_ablation} validates our Plan-and-Execute paradigm on T2I-CoReBench~\cite{li2026t2icorebench}. Comparing the model without thinking (Row~1) and with native thinking (Row~2) shows that explicit reasoning benefits image synthesis. However, merely feeding the object-level plan as enhanced prompt (Row~3) fails to unlock its full potential. In contrast, integrating the plan via our coarse-to-fine injection mechanisms (Row~4) effectively guides spatial execution, boosting the mean score from 82.9 to 85.2. Moreover, employing a stronger external understanding model to produce better plans (Row~5) further elevates the mean score to 86.3, confirming that our framework scales favorably with stronger upstream planning.
% \kr{if external model reasoning do well, then why we need unified model, why not simply hook up strong model reasoning with specialist t2i or editing model trained on our data? basically what's the gain with unified model}

\noindent\textbf{Ablation on Plan Injection Mechanisms.} 
Table~\ref{tab:ablation_plan_inject} compares different strategies for injecting object-level plans on COCO-MIG~\cite{zhou2024migc} and SpatialEdit-Bench~\cite{xiao2026spatialedit} under identical settings and plans. Simply feeding the plan as prompt (Row~1) struggles to follow target coordinates, while encoding layout cues into special text tokens as in MetaPoint~\cite{zhou2026metapoint} (Row~2) still falls short in multi-object attribute binding. For attention-level injection, scaling attention weights inside target boxes (Row~3) brings minor gains, whereas our Region-Aware Routing Attention (Row~4) explicitly routes each visual region to its description, substantially improving object-attribute binding. To further evaluate boundary precision, we introduce BBox MAE on COCO-MIG, measuring the pixel-level mean absolute error between generated and target box edges. Under the same routing mask, adding special text tokens offers limited improvement(Row~4 vs. Row~5), whereas our Boundary-Aligned RoPE (Row~6) captures exact sub-token boundary shifts beyond the quantized mask and substantially reduces BBox MAE. See Supp. for metric details and more ablations.

\begin{table}[!t]
\centering
\caption{Ablation on plan injection on COCO-MIG~\cite{zhou2024migc} and SpatialEdit-Bench~\cite{xiao2026spatialedit}. Attn.\ denotes attention, and BBox MAE is the mean absolute error of box coordinates in pixels.}
\label{tab:ablation_plan_inject}
\vspace{-6pt}
\setlength{\tabcolsep}{2.5pt}
\renewcommand{\arraystretch}{1.1}
\resizebox{\columnwidth}{!}{%
\begin{tabular}{lccccccc}
\toprule
& \multicolumn{4}{c}{COCO-MIG}
& \multicolumn{3}{c}{SpatialEdit-Bench} \\
\cmidrule(lr){2-5}
\cmidrule(lr){6-8}
Plan Injection Strategy
& $\vcenter{\hbox{\shortstack{Success\\Rate(\%)}}}\,\uparrow$
& $\vcenter{\hbox{\shortstack{ISR\\Avg.(\%)}}}\,\uparrow$
& $\vcenter{\hbox{\shortstack{mIoU\\Avg.}}}\,\uparrow$
& $\vcenter{\hbox{\shortstack{BBox\\MAE (px)}}}\,\downarrow$
& IoU$\uparrow$
& $S_{\mathrm{oc}}\uparrow$
& MS$\uparrow$ \\
\midrule

Only Text
& 31.13 & 71.25 & 62.50 & 125.46
& 0.182 & 0.431 & 0.203 \\

Special Text Tokens
& 38.12 & 81.75 & 69.82 & 113.32
& 0.309 & 0.507 & 0.393 \\

Text + Attn. Weight
& 35.75 & 72.62 & 59.95 & 69.81
& 0.485 & 0.482 & 0.472 \\

Text + Region-Aware Attn.
& 46.12 & 79.88 & 74.99 & 28.71
& 0.713 & 0.581 & 0.634 \\
\begin{tabular}[c]{@{}l@{ }l@{}}
Text & + Region-Aware Attn.\\
     & + Special Text Tokens
\end{tabular}
& 47.38  &  78.14 & 74.70 & 27.94
& 0.719 & 0.593 & 0.632 \\

\midrule
\begin{tabular}[c]{@{}l@{ }l@{}}
Text & + Region-Aware Attn.\\
     & + Boundary RoPE (Ours)
\end{tabular}
& \textbf{53.12}
& \textbf{87.91}
& \textbf{82.48}
& \textbf{6.69}
& \textbf{0.826}
& \textbf{0.647}
& \textbf{0.693} \\

\bottomrule
\end{tabular}%
}
\vspace{-15pt}
\end{table}

% \begin{table}[!t]
% \centering
% \caption{Ablation on object-level plan injection on COCO-MIG~\cite{zhou2024migc}. Attn.\ denotes attention, and BBox MAE is the mean absolute error of box coordinates in pixels.}
% \vspace{-10pt}
% \label{tab:ablation_plan_inject}
% \resizebox{\columnwidth}{!}{
% \begin{tabular}{lcccccc}
% \toprule
% Plan Injection Strategy
% & $\vcenter{\hbox{\shortstack{Success\\Rate(\%)}}}\,\uparrow$
% & $\vcenter{\hbox{\shortstack{ISR\\Avg.(\%)}}}\,\uparrow$
% & $\vcenter{\hbox{\shortstack{mIoU\\Avg.}}}\,\uparrow$
% & $\vcenter{\hbox{\shortstack{Global\\CLIP}}}\,\uparrow$
% & $\vcenter{\hbox{\shortstack{Local\\CLIP}}}\,\uparrow$
% & $\vcenter{\hbox{\shortstack{BBox \\MAE (px)}}}\,\downarrow$ \\
% \midrule

% Only Text
% & 31.13 & 71.25 & 62.50 & 27.29 & 22.64 & 125.46 \\

% Injecting Point via Text Tokens
% & 38.12 & 81.75 & 69.82 & 27.81 & 19.27 & 113.32 \\

% Text + Attn. Weight
% & 35.75 & 72.62 & 59.95 & 27.37 & 22.07 & 69.81 \\

% Text + Region-Aware Attn.
% & 46.12 & 79.88 & 74.99 & 27.99 & 22.06 & 28.71 \\

% \midrule
% \begin{tabular}[c]{@{}l@{ }l@{}}
% Text & + Region-Aware Attn.\\
%      & + Boundary RoPE (Ours)
% \end{tabular}
% & \textbf{53.12}
% & \textbf{87.91}
% & \textbf{82.48}
% & \textbf{28.23}
% & \textbf{22.66}
% & 6.69 \\

% \bottomrule
% \end{tabular}
% }
% \vspace{-10pt}
% \end{table}
\section{Conclusion}
In this paper, we present PreciseGen, a Plan-and-Execute framework that enables fine-grained image generation and editing in UMMs. PreciseGen leverages the understanding tower to construct object-level plans to guide synthesis. To faithfully execute these plans, we propose two coarse-to-fine injection mechanisms: Region-Aware Routing Attention for token-level localization and Boundary-Aligned RoPE for precise sub-token edge alignment. Furthermore, we introduce PreciseGen360K, a high-quality dataset providing detailed instance-level annotations. Overall, PreciseGen significantly advances fine-grained synthesis in UMMs, offering an effective, parameter-free paradigm for controllable multimodal generation and editing.

\noindent\textbf{Limitations and Future Work.} While effective for fine-grained synthesis, PreciseGen has two limitations. First, it may exhibit artifacts in extremely complex scenarios (see Supp.) due to the base model's capacity limits, which our method alone cannot fully overcome. Second, it relies on plan quality, as inaccuracies in the plan may affect the final synthesis. Scaling to stronger base models and incorporating plan verification are promising ways to address these issues. We leave these extensions for future research.

\section{LLM Usage Statement}
We employed Qwen3.8-27B~\cite{qwen38} for data filtering, spatial editing instruction generation, and instance-level annotation, alongside GPT-Image-2.5~\cite{openai2026gptimage25sunburst} to synthesize spatial editing pairs (detailed in Sec.~\ref{sec:precisegen360k}). Additionally, Codex and GPT assisted with code implementation, while GPT models supported external planning in the ablation study (Table~\ref{tab:object_level_plan_ablation}) as well as object detection and instance matching for the BBox MAE evaluation (detailed in the supplementary material). Specific model versions are reported in their respective sections.
\par

{
    \small
    \bibliographystyle{ieeenat_fullname}
    \bibliography{main}
}

% WARNING: do not forget to delete the supplementary pages from your submission 
% \input{sec/X_suppl}
\clearpage
\clearpage
\setcounter{page}{1}
\maketitlesupplementary

\section{Overview}
\label{sec:supp_overview}
 % organized into four sections,
In this supplementary file, we provide the following materials to complement the main paper:
\begin{itemize}
    \item Implementation details.
    \item PreciseGen360K dataset details.
    \item Qualitative results.
    \item Ablation study.
    \item Failure cases.
    \item Annotation and planning prompts.
    
\end{itemize}

\section{Implementation Details}
\label{sec:supp_impl}

\noindent\textbf{Attention Implementation.} We optimize both attention mechanisms for memory and computational efficiency. For Region-Aware Routing Attention, instead of materializing a dense pairwise mask, we store only the object ID of each object-caption token and per-object binary flags marking the visual tokens inside each bounding box. FlexAttention checks these flags via the object ID to compile a \texttt{BlockMask}, letting the GPU skip fully masked blocks, pass fully visible blocks directly, and evaluate token visibility on the fly only within partially visible blocks. For Boundary-Aligned RoPE, since coordinate shifts apply only when boundary visual tokens attend to their object captions, we avoid dense modification matrices or a second full attention pass. After the base routed attention, we gather only the active boundary queries and object-caption keys, compute local score updates along the shifted spatial dimensions, and merge them into the base output and softmax normalizer with negligible overhead.

\noindent\textbf{Implementation on BAGEL.} To verify generality across unified multimodal architectures, we also adapt our method to the BAGEL backbone~\cite{deng2025bagel}. Since BAGEL natively relies on 2D additive positional embeddings and 1D sequence RoPE, we retain these original encodings and append a 2D spatial RoPE in the unified transformer attention layers to support Boundary-Aligned RoPE. Following the native 1D RoPE, we leave the first half of each attention head unchanged and apply 2D spatial rotation to the second half, dividing it equally between height and width. Visual token queries and keys are rotated according to their 2D image-grid coordinates, whereas text tokens are assigned zero coordinates and remain unrotated. On this basis, for visual tokens intersecting object box boundaries, we shift their query spatial coordinates when attending to the corresponding object captions to facilitate boundary alignment.

\noindent\textbf{BBox MAE Metric.} To measure boundary alignment accuracy, we compute BBox MAE in pixels at a $1024 \times 1024$ resolution on COCO-MIG~\cite{zhou2024migc}. For each generated image, GPT-6.1-sol first detects objects and predicts their bounding boxes. It then establishes a one-to-one match between the detected and target instances according to the object descriptions. For each matched pair, we compute the mean absolute error between the predicted box $\hat{b}_i = (\hat{x}_{\min}, \allowbreak \hat{y}_{\min}, \allowbreak \hat{x}_{\max}, \allowbreak \hat{y}_{\max})$ and the target box $b_i = (x_{\min}, \allowbreak y_{\min}, \allowbreak x_{\max}, \allowbreak y_{\max})$ across the four edges as
\begin{equation}
\begin{aligned}
    e_i = \frac{1}{4}\Bigl( &|\hat{x}_{\min} - x_{\min}| + |\hat{y}_{\min} - y_{\min}| \\
    &+ |\hat{x}_{\max} - x_{\max}| + |\hat{y}_{\max} - y_{\max}| \Bigr).
\end{aligned}
\end{equation}
We average $e_i$ over all matched pairs across the benchmark, excluding unmatched targets and extra detections.

\section{PreciseGen360K Dataset Details}
\begin{figure*}[!t]
  \centering
   \includegraphics[width=1.0\linewidth]{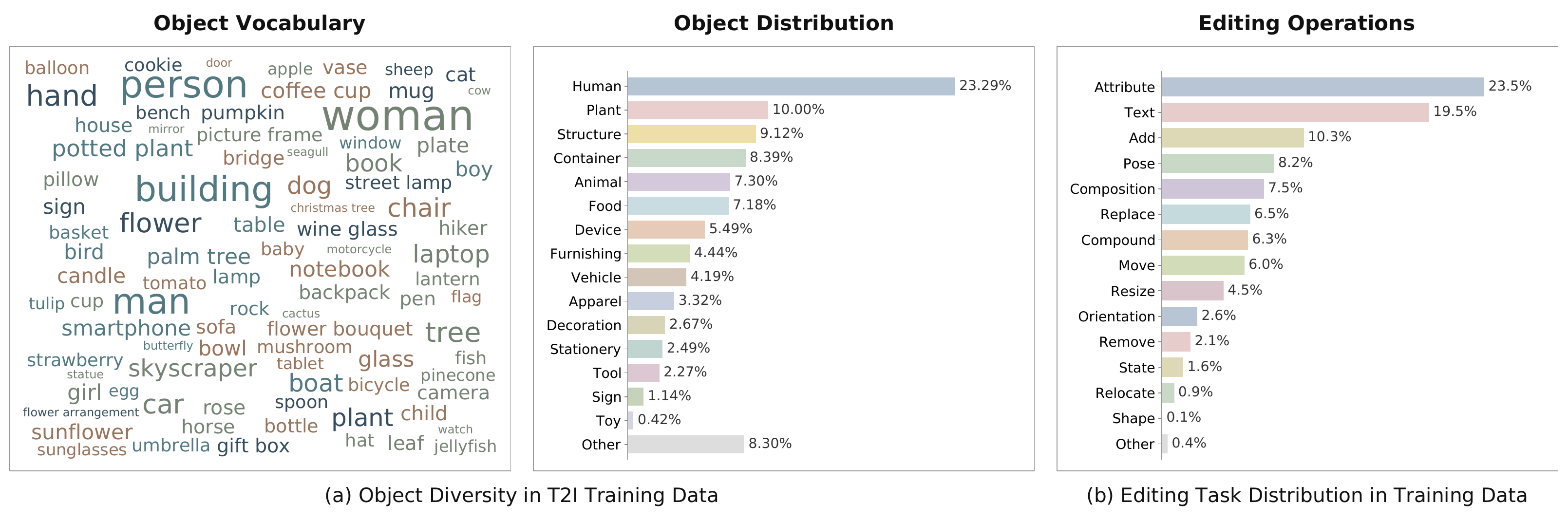}
   \vspace{-22pt}
   \caption{Statistical Distributions of the PreciseGen360K Dataset. (a) Object word cloud and category distribution specifically for the Multi-Instance Grounded Generation subset. (b) Distribution of different editing types across the editing pairs.}
   \label{fig:supp_dataset_stats}
\end{figure*}

We detail the statistics of the annotated PreciseGen360K subsets in Fig.~\ref{fig:supp_dataset_stats} to complement Sec.~\ref{sec:precisegen360k} of the main paper. Fig.~\ref{fig:supp_dataset_stats}~(a) shows the object word cloud and category distribution of the \textit{Multi-Instance Grounded Generation} subset, reflecting broad coverage across object categories and scenes. Fig.~\ref{fig:supp_dataset_stats}~(b) presents the operation distribution across the semantic and spatial editing subsets. These annotated pairs cover diverse editing types, spanning localized semantic modifications, fine-grained spatial transformations, and multi-step compound instructions.

\begin{figure*}[!t]
  \centering
   \includegraphics[width=1.0\linewidth]{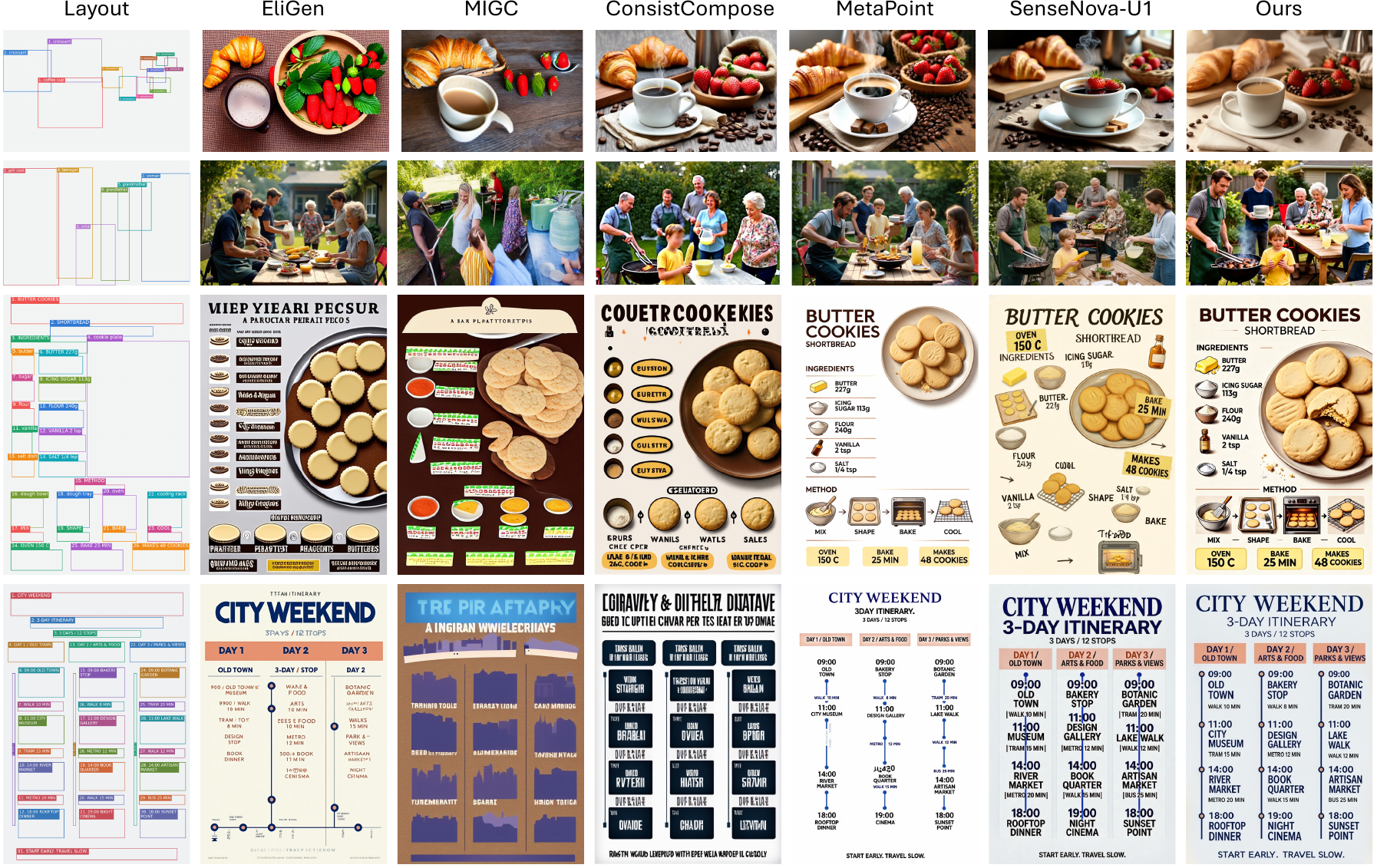}
   \vspace{-20pt}
   \caption{Qualitative comparisons for layout-controlled image generation. Across both multi-object natural scenes (rows 1–2) and dense text layouts (rows 3–4), our method produces better layout alignment, image quality, and text rendering. While prior methods often struggle with dense bounding boxes or generate garbled text, ours follows the input layouts more reliably. Please zoom in for details.}
   \label{fig:supp_layout_img_gen}
\end{figure*}

\begin{figure*}[!t]
  \centering
   \includegraphics[width=1.0\linewidth]{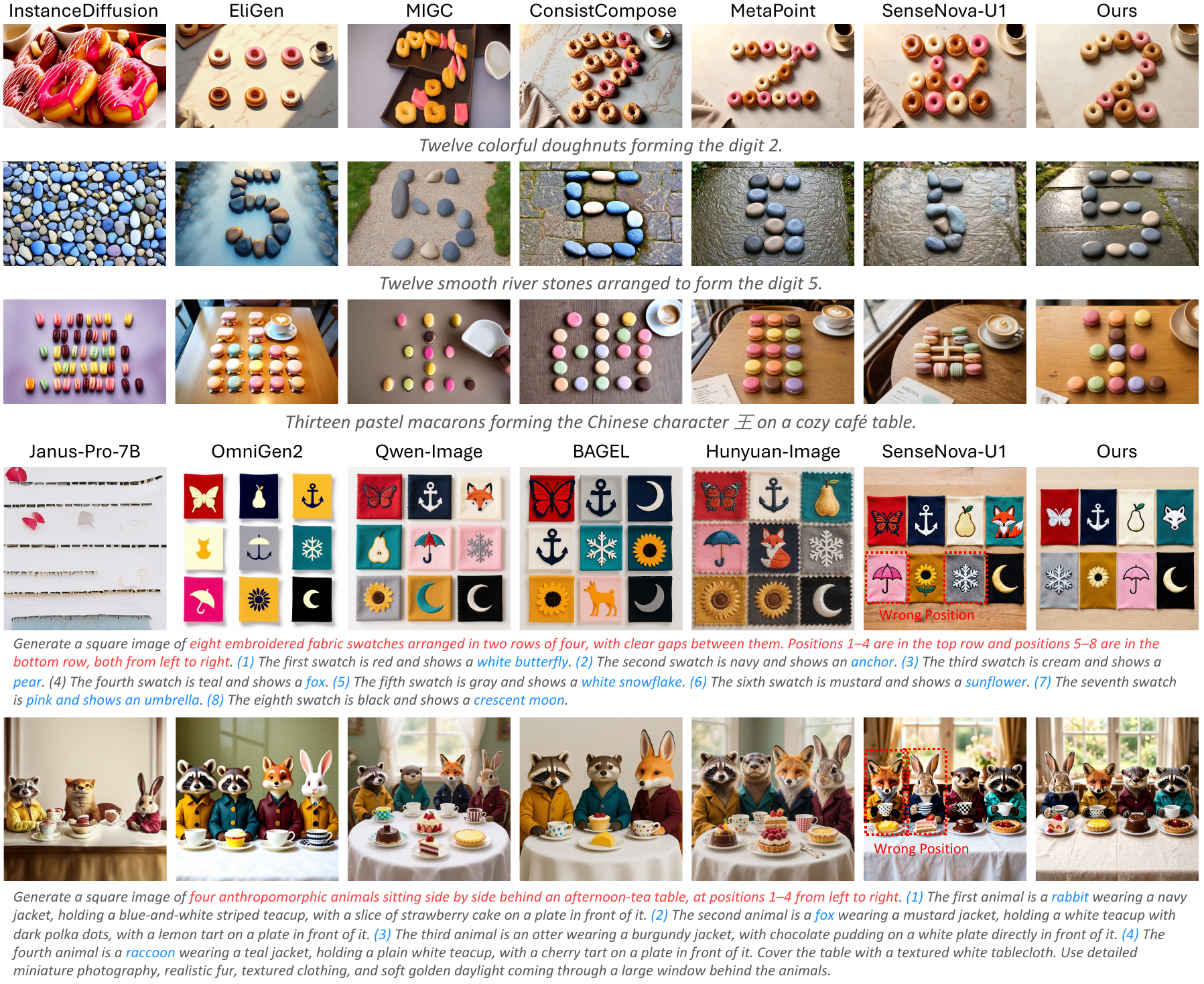}
   \vspace{-20pt}
   \caption{Qualitative comparisons for compositional image generation. Across both precise counting with shape arrangement (rows 1–3) and multi-object scenes with strict positional and attribute constraints (rows 4–5), our method achieves better counting accuracy, spatial placement, and attribute binding. While existing baselines often produce wrong object counts, break the target shapes, or misplace objects (marked in red), ours follows the text prompts more reliably. Please zoom in for details and comparisons.}
   \label{fig:supp_composition_gen}
\end{figure*}

\begin{figure*}[!t]
  \centering
   \includegraphics[width=1.0\linewidth]{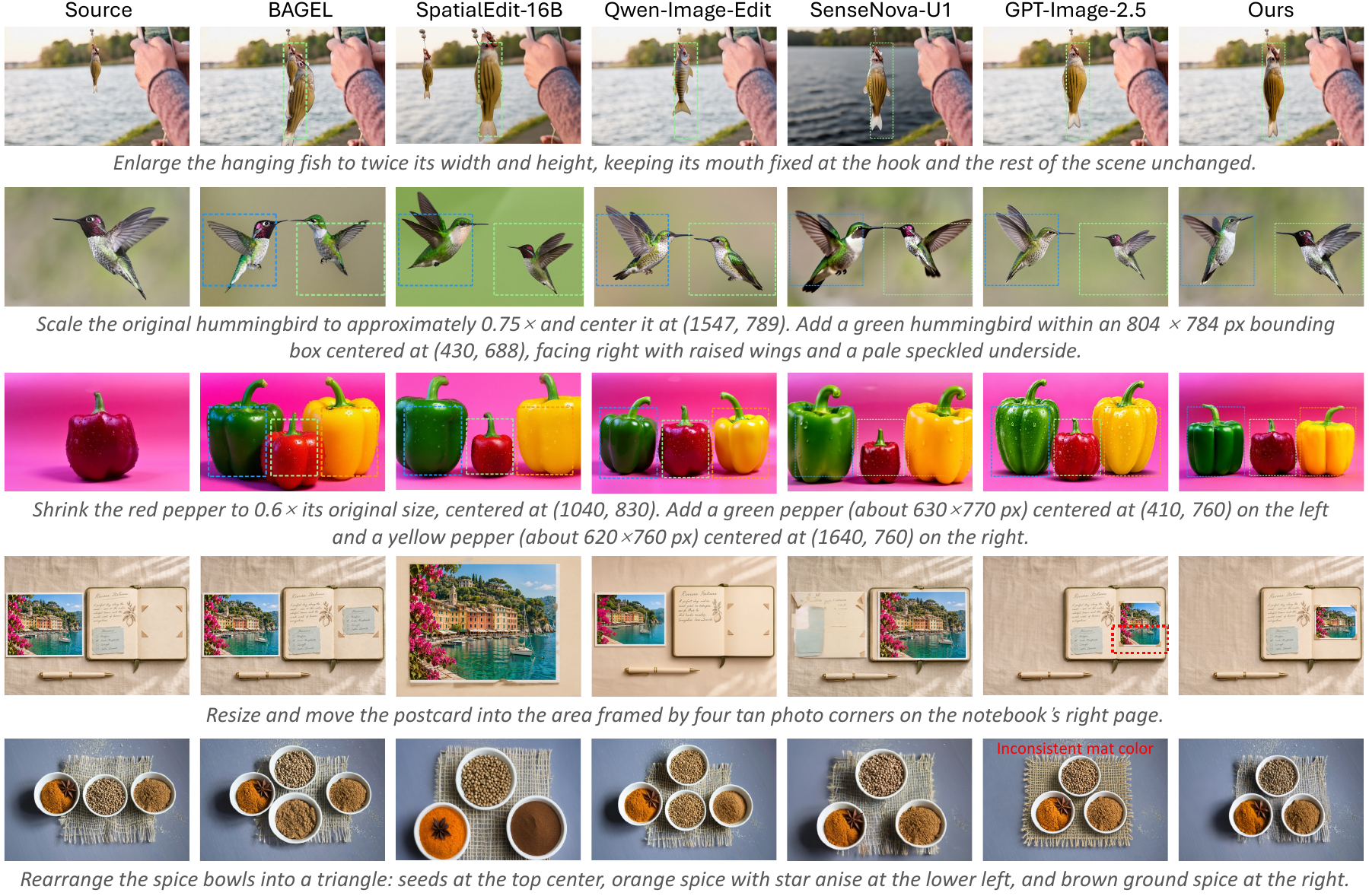}
   \vspace{-20pt}
   \caption{Qualitative comparison results for fine-grained image editing. Dashed boxes in the top three rows denote target regions for object scaling, repositioning, and addition, while red annotations in the bottom two rows highlight boundary misalignment and mat color shift in GPT-Image-2.5~\cite{openai2026gptimage25sunburst}. Across these precise editing tasks, our method follows the requested spatial constraints while preserving object identity and background consistency. Please zoom in for details and comparisons.}
   \label{fig:supp_editing_case}
\end{figure*}

\section{Qualitative Results}
\noindent\textbf{Layout-Controlled Generation.} In the top two rows of Fig.~\ref{fig:supp_layout_img_gen}, EliGen~\cite{zhang2025eligen} and MIGC~\cite{zhou2024migc} produce unnatural object arrangements in row 1 and distorted human poses in row 2. Although ConsistCompose~\cite{shi2026ConsistCompose}, MetaPoint~\cite{zhou2026metapoint}, and SenseNova-U1~\cite{sensenova2026sensenovau1} improve visual realism, they still suffer from spatial drift and crowding across adjacent boxes. By contrast, our method places each instance within its target box while preserving coherent scene composition. In the bottom two rows with dense text-rich layouts, EliGen, MIGC, and ConsistCompose generate garbled text and broken graphic structure. MetaPoint follows the coarse layout but renders blurry small text, whereas SenseNova-U1 produces legible text at the expense of layout fidelity, misplacing elements in row 3 and misaligning text blocks in row 4. Our approach adheres closely to the dense box constraints while rendering legible text and well-structured layouts.

\noindent\textbf{Compositional Image Generation.} As shown in Fig.~\ref{fig:supp_composition_gen} (rows 1--3), on prompts requiring both exact object counts and specific spatial arrangements, InstanceDiffusion~\cite{wang2024instancediffusion}
fails to form the target shapes and produces severe counting errors. EliGen~\cite{zhang2025eligen}, MIGC~\cite{zhou2024migc}, ConsistCompose~\cite{shi2026ConsistCompose}, and MetaPoint~\cite{zhou2026metapoint} either generate wrong object counts (rows 1--2) or fail to construct the intended character structure (row 3). SenseNova-U1~\cite{sensenova2026sensenovau1} partially captures the target shapes but still suffers from count mismatches and irregular placement. In contrast, our method generates the exact requested counts while arranging the objects into clean, recognizable digits (rows 1--2) and the target Chinese character (row 3). In the bottom two rows with strict positional and attribute constraints, Janus-Pro-7B~\cite{chen2025janus} fails to follow the prompt structure. OmniGen2~\cite{wu2025omnigen2}, Qwen-Image~\cite{wu2025qwenimagetechnicalreport}, BAGEL~\cite{deng2025bagel}, and Hunyuan-Image~\cite{cao2025hunyuanimage} struggle with both global layout and entity ordering, generating an incorrect $3\times 3$ grid instead of the requested $2\times 4$ layout (row 4) and misplacing the animals along with their attributes (row 5). SenseNova-U1~\cite{sensenova2026sensenovau1} produces the right overall structure and most attributes, yet still swaps the positions of specific objects (highlighted by the red boxes), reversing the snowflake and umbrella swatches in row 4 as well as the rabbit and fox in row 5. However, our approach accurately binds each object's attributes to its specified position, reliably satisfying these complex compositional constraints.

\begin{figure*}[!t]
  \centering
   \includegraphics[width=1.0\linewidth]{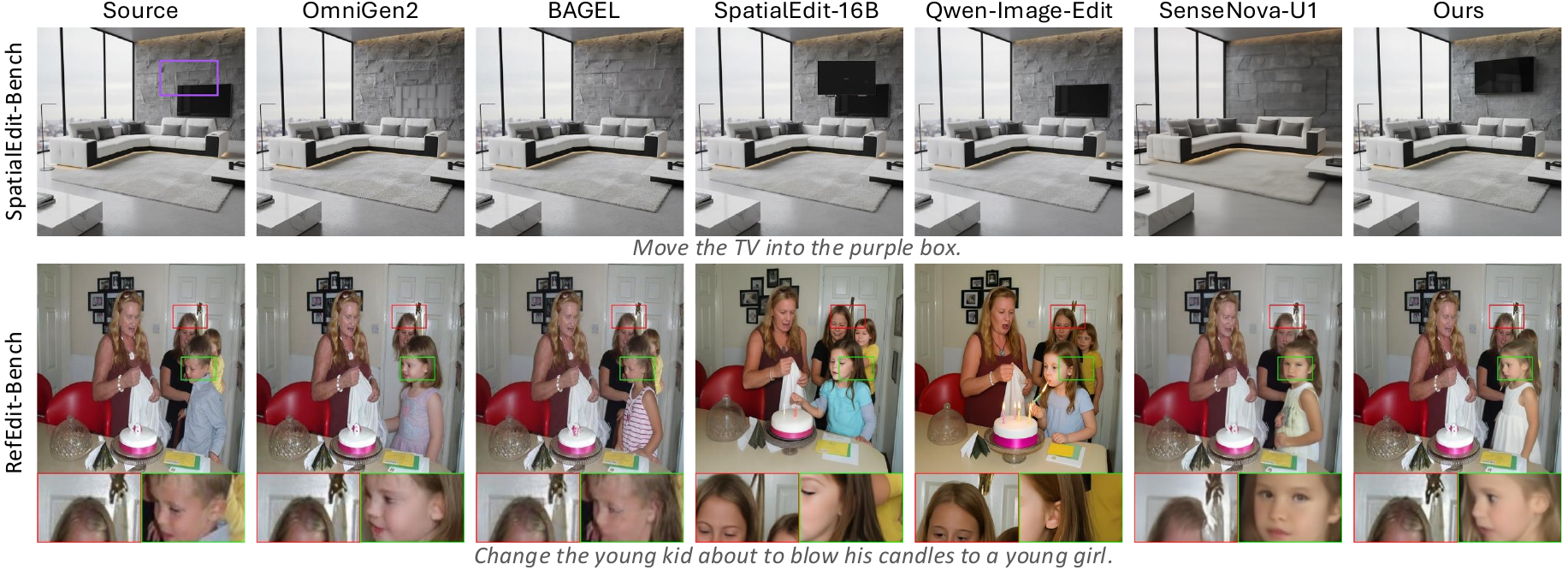}
   \vspace{-20pt}
   \caption{Qualitative comparison results for fine-grained image editing tasks on SpatialEdit-Bench~\cite{xiao2026spatialedit} and RefEdit-Bench~\cite{refedit}. In the top row, the purple box denotes the target location for moving the TV. In the bottom row, the \textcolor{red}{red} box and its bottom zoomed-in view highlight the non-target background subject to verify identity preservation, while the \textcolor{green!60!black}{green} ones focus on the target foreground subject to inspect fine-grained editing quality.}
   \label{fig:spatial_ref_bench}
\end{figure*}

\begin{figure*}[!t]
  \centering
   \includegraphics[width=1.0\linewidth]{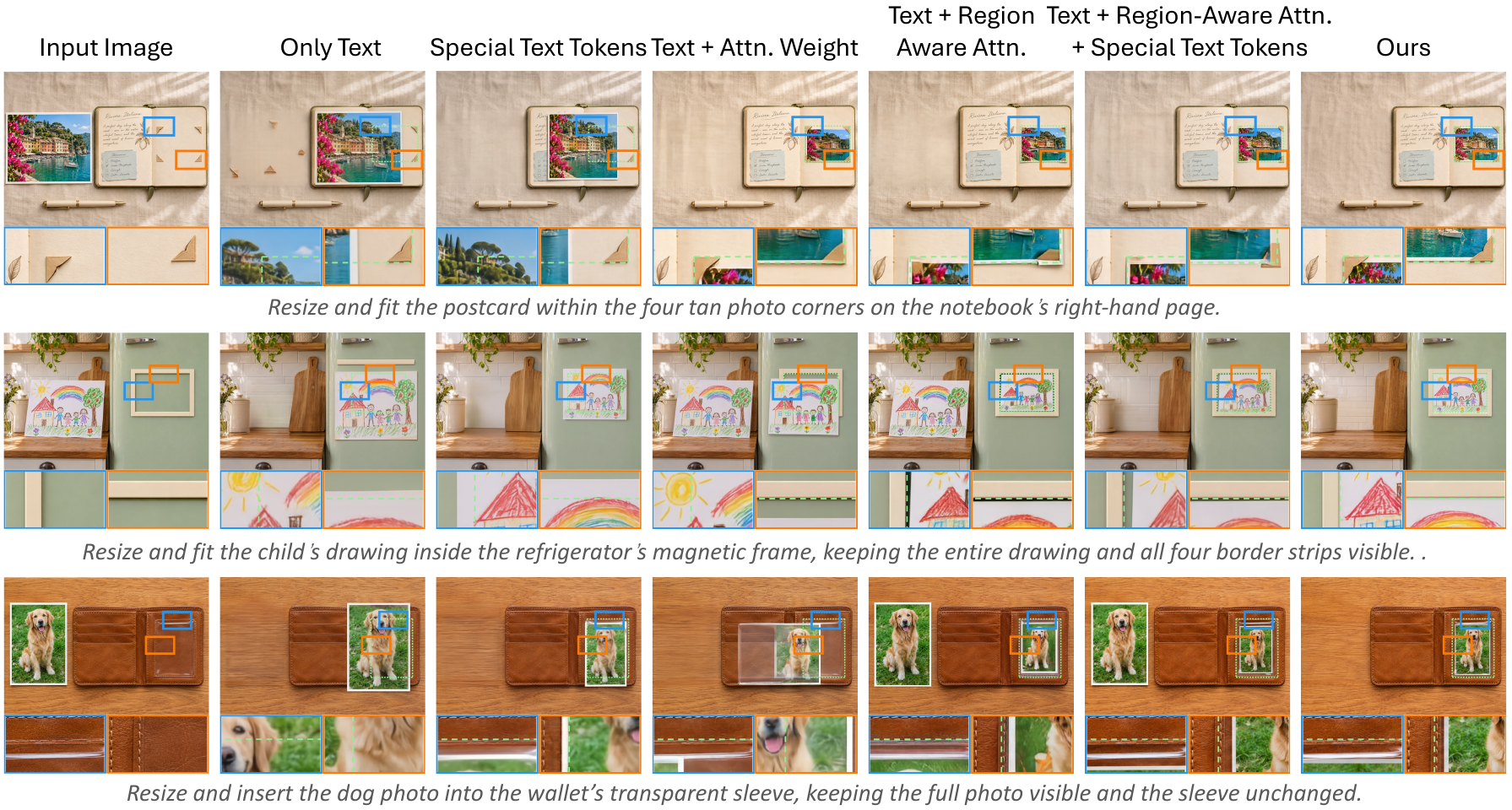}
   \vspace{-20pt}
    \caption{Qualitative ablation on plan injection strategies for spatial editing (Table~\ref{tab:ablation_plan_inject} in the main paper). Dashed boxes mark target regions, with \textcolor{blue}{blue} and \textcolor{orange}{orange} patches zoomed in below. While ablated variants fail to fit objects accurately or leave visible edge offsets, our full method with Boundary-Aligned RoPE aligns edited objects tightly within the target boundaries. Zoom in for details.}
   \label{fig:supp_ablation_inject_edit}
\end{figure*}

\begin{figure*}[!t]
  \centering
   \includegraphics[width=1.0\linewidth]{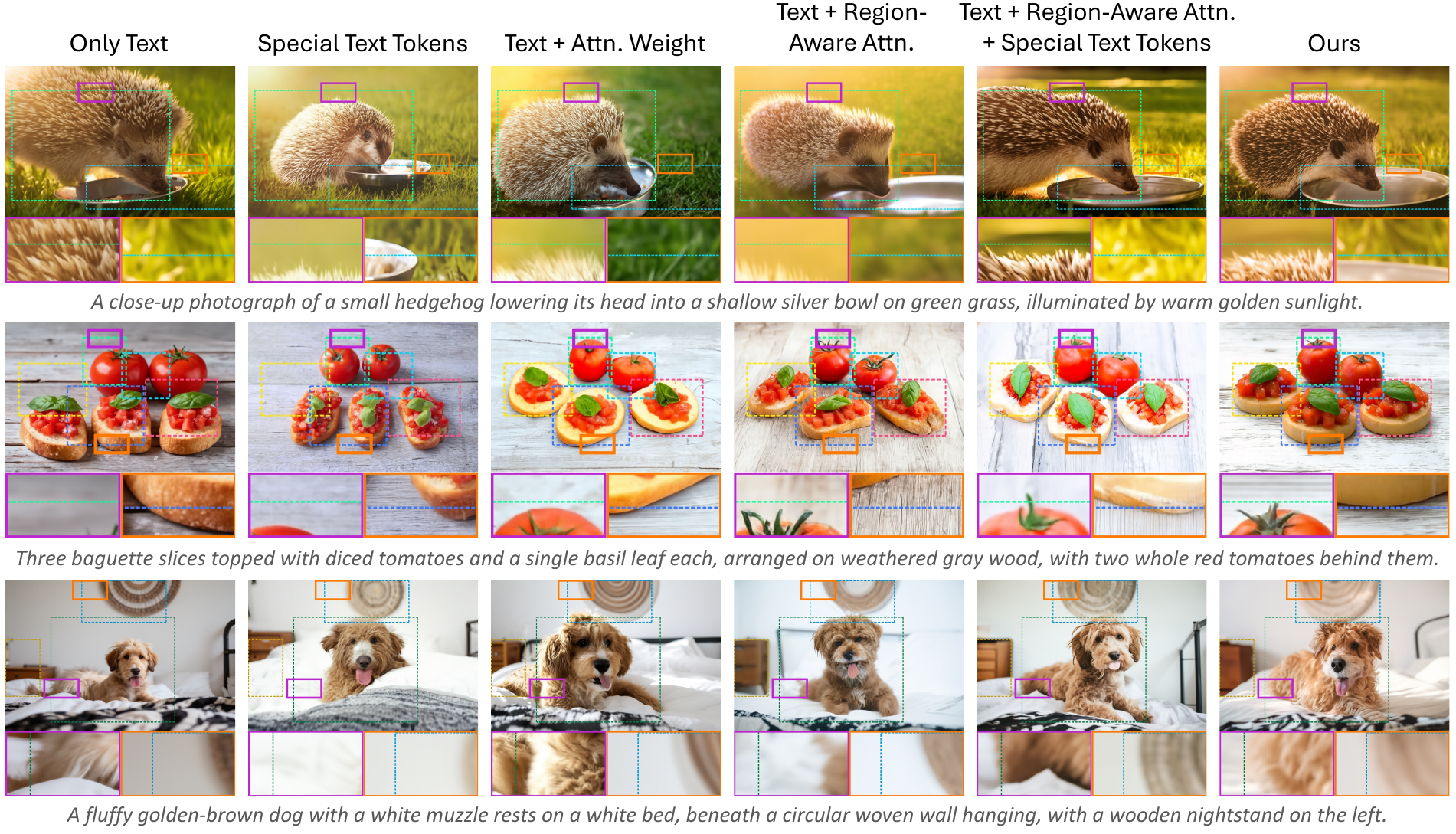}
   \vspace{-20pt}
   \caption{Qualitative ablation on plan injection strategies (Table~\ref{tab:ablation_plan_inject} in the main paper). Dashed boxes show target layouts, with \textcolor[HTML]{9E2A8B}{purple} and \textcolor[HTML]{D97828}{orange} patches zoomed in below. While ablated variants miss the target boxes or leave visible edge offsets, our full method with Boundary-Aligned RoPE aligns object edges tightly with the dashed boundaries. Zoom in for details.}
   \label{fig:supp_ablation_for_injection}
\end{figure*}

\noindent\textbf{Fine-Grained Image Editing.} In the top three rows of Fig.~\ref{fig:supp_editing_case}, BAGEL~\cite{deng2025bagel}, SpatialEdit-16B~\cite{xiao2026spatialedit}, Qwen-Image-Edit~\cite{wu2025qwenimagetechnicalreport}, and SenseNova-U1~\cite{sensenova2026sensenovau1} produce inaccurate sizes and placements, with SpatialEdit-16B duplicating the fish and SenseNova-U1 altering the background in row 1. GPT-Image-2.5~\cite{openai2026gptimage25sunburst} preserves the scene better, yet misaligns the hummingbirds with their target boxes in row 2 and extends the peppers beyond their boundaries in row 3. In row 4, BAGEL and Qwen-Image-Edit leave the photograph unmoved, SenseNova-U1 fails to fit it into the photo corners, and SpatialEdit-16B disrupts the notebook scene. In row 5, BAGEL and Qwen-Image-Edit add an extra bowl, SpatialEdit-16B alters the bowl proportions and contents, and SenseNova-U1 darkens the lighting. Although GPT-Image-2.5 follows both instructions more closely, the red annotations highlight its corner misalignment in row 4 and mat color shift in row 5. Across all cases, our method aligns edited and added instances with the target regions while preserving object identity and background consistency.

\noindent\textbf{SpatialEdit-Bench \& RefEdit-Bench.} As shown in Fig.~\ref{fig:spatial_ref_bench} (top), for precise spatial manipulation, OmniGen2~\cite{wu2025omnigen2}, BAGEL~\cite{deng2025bagel}, and SenseNova-U1-8B~\cite{sensenova2026sensenovau1} erroneously remove the TV instead of relocating it into the target box, while SpatialEdit-16B~\cite{xiao2026spatialedit} and Qwen-Image-Edit~\cite{wu2025qwenimagetechnicalreport} leave it at its original position. In contrast, our method accurately places the TV into the target region. In the bottom row, our approach faithfully executes the complex edit while preserving unedited regions (red zoomed-in patches), benefiting from our method that restricts edits to target zones and leaves non-target areas undisturbed. Conversely, OmniGen2~\cite{wu2025omnigen2} loses the woman's body in the background, BAGEL~\cite{deng2025bagel} fails to edit the boy, and both SpatialEdit-16B~\cite{xiao2026spatialedit} and Qwen-Image-Edit~\cite{wu2025qwenimagetechnicalreport} suffer from severe global color shifts and unintended background alterations.

\section{Ablation Study}
\noindent\textbf{Qualitative Ablation on Plan Injection.} To complement Table~\ref{tab:ablation_plan_inject} of the main paper, Figs.~\ref{fig:supp_ablation_inject_edit} and~\ref{fig:supp_ablation_for_injection} compare the six plan injection variants on spatial editing and text-to-image generation under identical plans, with dashed boxes marking target regions and zoomed crops highlighting boundary details. Without region-level routing, Only Text and Special Text Tokens often misplace or fail to properly resize key objects (e.g., the postcard and dog photo in Fig.~\ref{fig:supp_ablation_inject_edit}, or the hedgehog and dog in Fig.~\ref{fig:supp_ablation_for_injection}), while Text + Attn. Weight still yields noticeable spatial drift, such as misaligned frames, an enlarged bowl, or shifted tomatoes. Region-Aware Routing Attention (with or without Special Text Tokens) improves coarse localization, yet the boundary crops still show clear offsets along the dashed borders due to token-level mask quantization, consistent with the minor BBox MAE change from 28.71\,px to 27.94\,px. Incorporating Boundary-Aligned RoPE resolves these sub-token offsets and tightly aligns object contours with the target borders across both tasks---fitting the postcard into the photo corners, the drawing inside the magnetic frame, and the dog photo into the wallet sleeve (Fig.~\ref{fig:supp_ablation_inject_edit}), as well as aligning the bowl rim, baguette edge, and dog contour (Fig.~\ref{fig:supp_ablation_for_injection}). This visual precision matches the drop in BBox MAE to 6.69\,px.

\begin{table}[!t]
\centering
\caption{Ablation on general T2I data on COCO-MIG~\cite{zhou2024migc}.}
\vspace{-8pt}
\label{tab:supp_data_ablation_t2i}
\begingroup
\setlength{\tabcolsep}{4pt}
\renewcommand{\arraystretch}{1.1}
\setlength{\aboverulesep}{1pt}
\setlength{\belowrulesep}{1pt}
\newcommand{\ablhead}[1]{%
  \begin{tabular}[c]{@{}c@{}}#1\end{tabular}%
}
\resizebox{\columnwidth}{!}{%
\begin{tabular}{@{}lccccc@{}}
\toprule
Training Data
& \ablhead{Success\\Rate(\%) $\uparrow$}
& \ablhead{ISR\\Avg.(\%) $\uparrow$}
& \ablhead{mIoU\\Avg. $\uparrow$}
& \ablhead{Global\\CLIP $\uparrow$}
& \ablhead{Local\\CLIP $\uparrow$} \\
\midrule
w/o General T2I
& 53.00 & \textbf{88.19 }&\textbf{82.53} & 27.98 & 21.89 \\
\midrule
Full (Ours)
&\textbf{53.12} & 87.91 & 82.48 & \textbf{28.23} & \textbf{22.66} \\
\bottomrule
\end{tabular}%
}
\endgroup
\end{table}

\begin{table}[!t]
\centering
\caption{Ablation on GPT-synthesized spatial editing data on SpatialEdit-Bench~\cite{xiao2026spatialedit}.}
\vspace{-8pt}
\label{tab:supp_data_ablation_spatial}
\begingroup
\small
\setlength{\tabcolsep}{4pt}
\renewcommand{\arraystretch}{1.1}
\setlength{\aboverulesep}{1pt}
\setlength{\belowrulesep}{1pt}
\begin{tabular*}{\columnwidth}{@{\extracolsep{\fill}}lccc@{}}
\toprule
Training Data
& IoU $\uparrow$
& $S_{\mathrm{oc}}$ $\uparrow$
& MS $\uparrow$ \\
\midrule
w/o GPT Spatial Edit
& 0.809 & 0.639 & 0.675 \\
\midrule
Full (Ours)
& \textbf{0.826} & \textbf{0.647} & \textbf{0.693} \\
\bottomrule
\end{tabular*}
\endgroup
\end{table}

\noindent\textbf{Ablation on Training Data.} To verify the necessity of mixing a proportion of pure T2I data and incorporating GPT-synthesized spatial editing pairs during training, we conduct ablations on these two subsets of PreciseGen360K. As shown in Table~\ref{tab:supp_data_ablation_t2i}, incorporating the general T2I data maintains comparable localization performance on COCO-MIG~\cite{zhou2024migc} while improving Global CLIP, Local CLIP, and overall Success Rate, with Local CLIP rising from 21.89 to 22.66. This confirms that mixing general T2I samples helps preserve the base model's generative capability and yields better synthesis quality. Meanwhile, Table~\ref{tab:supp_data_ablation_spatial} demonstrates that adding the GPT-synthesized spatial editing pairs delivers consistent gains across all metrics on SpatialEdit-Bench~\cite{xiao2026spatialedit}, improving IoU from 0.809 to 0.826 and MS from 0.675 to 0.693. These gains indicate that including the synthesized pairs further strengthens spatial editing accuracy and output quality, validating the value of constructing this spatial editing subset.

\begin{figure}[!t]
  \centering
   \includegraphics[width=1.0\linewidth]{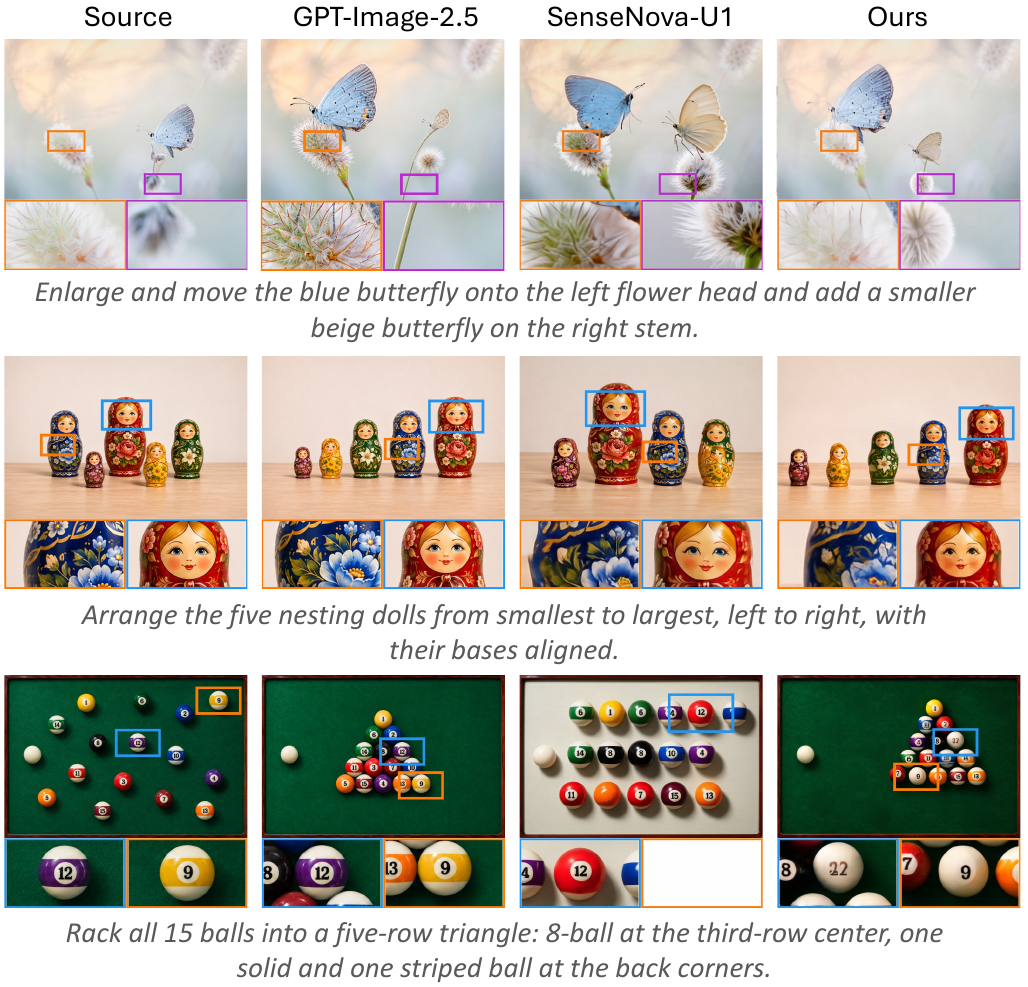}
   \vspace{-20pt}
   \caption{Failure cases in challenging scenarios. Colored boxes and zoomed-in crops highlight local regions with residual artifacts or fine-detail degradation. Despite clear spatial improvements over the base model SenseNova-U1~\cite{sensenova2026sensenovau1}, these difficult cases remain hard to resolve with our method alone.}
   \label{fig:supp_failure_case}
\end{figure}

\section{Failure Cases}
We show failure cases under challenging scenarios in Fig.~\ref{fig:supp_failure_case}, alongside the base model SenseNova-U1~\cite{sensenova2026sensenovau1} and GPT-Image-2.5~\cite{openai2026gptimage25sunburst}. While our method clearly improves spatial execution over SenseNova-U1, these difficult cases remain constrained by the base model's capacity limits. In row 1, our approach avoids the large duplicate butterfly and background shift in SenseNova-U1, yet leaves a faint residual trace at the original position. In row 2, it orders the five nesting dolls properly where SenseNova-U1 fails, but softens fine floral patterns and facial details compared to GPT-Image-2.5. Under the dense 15-ball rearrangement in row 3, it forms the requested triangular rack instead of the disrupted layout from SenseNova-U1, yet distorts small digits and markings. These local artifacts and detail losses reflect reconstruction bottlenecks of the underlying backbone that our method alone cannot overcome, motivating future adaptation to stronger foundation models.

% 
% Having the supplementary compiled together with the main paper means that:
% % 
% \begin{itemize}
% \item The supplementary can back-reference sections of the main paper, for example, we can refer to \cref{sec:intro};
% \item The main paper can forward reference sub-sections within the supplementary explicitly (e.g. referring to a particular experiment); 
% \item When submitted to arXiv, the supplementary will already included at the end of the paper.
% \end{itemize}
% % 
% To split the supplementary pages from the main paper, you can use \href{https://support.apple.com/en-ca/guide/preview/prvw11793/mac#:~:text=Delete%20a%20page%20from%20a,or%20choose%20Edit%20%3E%20Delete).}{Preview (on macOS)}, \href{https://www.adobe.com/acrobat/how-to/delete-pages-from-pdf.html#:~:text=Choose%20%E2%80%9CTools%E2%80%9D%20%3E%20%E2%80%9COrganize,or%20pages%20from%20the%20file.}{Adobe Acrobat} (on all OSs), as well as \href{https://superuser.com/questions/517986/is-it-possible-to-delete-some-pages-of-a-pdf-document}{command line tools}.
\end{document}